\documentclass[12pt]{article}

\usepackage{fullpage}

\usepackage{graphicx}
\usepackage{pgfplots}

\let\oldparagraph\paragraph
\renewcommand{\paragraph}[1]{\oldparagraph{{#1.}}}

\usepackage{amsmath,amssymb,amsthm,enumitem,mathtools}

\usepackage{multirow}
\usepackage{algorithm}
\usepackage[noend]{algpseudocode}
\usepackage{subcaption}

\usepackage{booktabs}
\let\oldtabular\tabular
\let\endoldtabular\endtabular
\renewenvironment{tabular}{\oldtabular}{\endoldtabular}

\usepackage{adjustbox}

\usepackage[hidelinks]{hyperref}
\newcommand{\ones}{\mathbf 1}
\newcommand{\reals}{{\mathbf R}}

\newcommand{\Tr}{\mathop{\bf Tr}}

\newcommand{\Expect}{\mathop{\bf E{}}\nolimits}
\newcommand{\Prob}{\mathop{\bf prob}}

\newcommand{\dist}{\mathop{\bf dist{}}}

\newcommand{\sign}{\mathop{\bf sign}}

\newcommand{\Sec}{Section\;}

\newtheorem{theorem}{Theorem}[section]
\newtheorem{lemma}{Lemma}[section]

\newtheorem{proposition}{Proposition}[section]
\newtheorem{assumption}{Assumption}[section]

\theoremstyle{definition}
\newtheorem{definition}{Definition}[section]

\theoremstyle{remark}
\newtheorem{example}{Example}[section]

\newtheorem{remark}{Remark}[section]

\newcommand{\KL}{\mathop{\bf KL}\nolimits}
\newcommand{\cvar}{\mathop{\bf CVaR}\nolimits}
\newcommand{\Lag}{\mathcal L}
\newcommand{\I}{\mathcal I}
\newcommand{\X}{\mathcal X}
\newcommand{\sym}{\mathop{\bf sym}}

\title{Learning Constrained Transport Maps for\\ Generative Models}
\author{%
Irina Wang\textsuperscript{1} \qquad
Jieh-Sheng Hsu\textsuperscript{2} \qquad
Yunqin Zhu\textsuperscript{1} \qquad
Yao Xie\textsuperscript{1}\\[1ex]
{\normalsize \textsuperscript{1}H.\ Milton Stewart School of Industrial and Systems Engineering}\\
{\normalsize \textsuperscript{2}School of Electrical and Computer Engineering}\\
{\normalsize Georgia Institute of Technology}}
\date{December 29, 2026}

\begin{document}
\maketitle

\begin{abstract}

Pretrained generative models are often deployed under constraints that were absent from their training, such as new obstacles in the workspace of a robot. Retraining the model for each new constraint is costly, and impossible when only its samples are available, while projecting infeasible samples onto the constraint set collapses their mass onto its boundary. We develop an optimization framework for transport maps that correct the samples and leave the model unchanged. The framework minimizes the displacement of the samples over a parametrized family of maps, subject to a chance constraint on the transported distribution and a hard constraint at every point of a designated set of inputs, with an entropy term that keeps the map from collapsing mass. It covers neural networks, nonconvex constraints, and maps that tear between separated targets, since we only require the map to be Lipschitz on each of finitely many cells. To solve the problem, we propose a proximal majorize--minimize method that finds stationary points at the rate $O(1/k)$, and a global solution of a convex upper bound when the constraints are convex and the maps are linear in their parameters and strongly monotone. We also give explicit margins under which constraints imposed at finitely many points and samples hold on the whole designated set and, with high probability, under the original distribution. In experiments, the map corrects the plans of a pretrained robotic policy, and on a planar problem with a nonconvex target, tearing lowers the displacement by a factor of about five.
\end{abstract}

\section{Introduction}\label{sec:intro}

Pretrained generative models are often deployed under constraints that were absent from their training. A robotic policy, for example, may generate trajectories that intersect obstacles in a new workspace. Some constraints concern the distribution as a whole, such as a bound on the fraction of samples that fall outside a safe set. Others concern individual inputs, such as a prescribed destination for every point of a designated region.

There are several ways to enforce such constraints. Retraining or fine-tuning adapts the model itself, but it is costly to repeat for each new constraint. A growing literature instead builds the constraints into the generative process, through projections~\cite{christopher2024constrained}, a landing mechanism~\cite{jeon2026landing}, a map from the constraint set to a ball~\cite{li2026gauge}, or dual variables that evolve with the samples~\cite{kurtz2026lagrangian}. Both approaches require access to the model, which may be available only through its samples. Discarding or projecting the samples that violate the constraints needs no such access, but it can distort the distribution in ways that are hard to control.

In this paper, we develop an optimization framework for transport maps that correct the samples and leave the model unchanged. We seek a map $T$ that moves each sample as little as possible while making the transported samples satisfy the constraints. The law $T_\#P$ of the transported samples is the new distribution, and we deploy the map when new samples arrive.

\paragraph{The constrained transport problem}
Let $\mathcal P_2$ be the set of probability distributions on $\reals^d$ with finite second moment, and let $\mathcal P_2^r\subset\mathcal P_2$ be the set of those that have a density.
We consider $P\in\mathcal P_2^r$, and let $L^2(P)$ be the space of maps $T:\reals^d\to\reals^d$ with $\Expect\|T(X)\|_2^2<\infty$ for $X\sim P$.
With $X\sim P$ a sample from the original distribution $P$, the problem in its simplest form is
\[
	\begin{array}{ll}
		\text{minimize} & \Expect\|T(X)-X\|_2^2\\
		\text{subject to} & \Prob\{T(X)\in\Omega\}\ge1-\delta,\\
		& g(T(x))\le0\quad\text{for $x\in\I$},
	\end{array}
\]
where the map $T\in L^2(P)$ is the optimization variable, $\Omega\subseteq\reals^d$ is a target set, and $\delta$ is the allowed probability of missing it.
The hard constraint $g(T(x))\le0$ must hold at every point $x$ of a designated set $\I$.
The objective, the mean squared displacement, is at least the squared Wasserstein distance between $P$ and $T_\#P$, so a feasible map with a small objective keeps $T_\#P$ close to $P$.

\paragraph{Moving each sample}
The simplest approach treats the images of the samples, rather than the map, as the variables.
For fixed multipliers the Lagrangian of the problem then decouples across points, so each image can be computed separately, as in particle methods for Wasserstein distributionally robust optimization~\cite{cheng2025worst,sinha2018certifying}.
Under the hard constraint alone, for instance, the image of each point of $\I$ is its projection onto the set $\{g\le0\}$.
This approach is simple, but it has three limitations.
\begin{enumerate}[label=(\alph*)]
\item Projecting onto a set collapses the mass outside the set onto its boundary, so $T_\#P$ has no density, and is a poor model of the constrained distribution.
\item The approach computes only the images of the samples, whereas the hard constraint must hold at every point of the designated set.
A map that satisfies the hard constraint with any margin at finitely many points can still violate it in between, unless its continuity is controlled.
\item When the target consists of separated regions, nearby samples may be sent to different regions, so optimal maps are discontinuous~\cite{caffarelli1992,kitagawa2019free}.
A continuous map fitted to the images, such as a neural network, then cannot represent them~\cite{lei2019mode}.
\end{enumerate}

\paragraph{Goal and contributions}
In this paper, we compute a map instead of the images of the samples, and we design the problem so that it addresses each of these limitations.
The entropy of the image relative to a reference measure, which we add to the objective, addresses the first, because a map that compresses mass onto a null set has infinite entropy.
A Lipschitz bound on the map addresses the second, because it extends the hard constraint from finitely many points to the whole designated set.
Imposing this bound only within each of finitely many fixed cells addresses the third, because the map may then tear across the cell boundaries and reach a target split into separate regions.
Our contributions are the following.
\begin{enumerate}[label=(\alph*)]
\item We show that the entropy of the image of a piecewise Lipschitz map is, up to a constant, a volume term plus a potential plus the entropy of the preimage.
The last term vanishes for injective maps, and we bound the sum of the first two from above by a function that touches it at any given map and is convex in the derivative of the map.
\item We propose a proximal majorize--minimize method whose steps are solved by projected gradient descent--ascent on the parameters of the map and the multipliers.
It finds stationary points at the rate $O(1/k)$, with a last-iterate rate $O(1/t)$ for each step, for maps that depend nonlinearly on their parameters and for nonconvex constraints.
When the family is linear, the constraints are convex, and the maps are strongly monotone, the same method finds a global solution of a convex problem whose entropy term is an upper bound, at the rate $O(1/k)$.
\item We show that a map whose pieces are strongly monotone and send their cells to disjoint regions does not fold, collapse, or overlap, at the samples or between them.
When these conditions are imposed on the parameters, the algorithm minimizes the entropy and not a lower bound of it.
The conditions can be checked on a finite grid.
\item We show that if the hard constraint holds with an explicit margin on a finite grid, then it holds at every point of the designated set, and if the chance constraint holds with an explicit margin on the samples, then it holds under $P$ with high probability.
\item We show how to choose the cells from the target and the hard-constraint set, by alternating a labeling of the samples with a transport problem, and by placing the boundaries with a large-margin classification of the labels.
A margin on the scores that define the cells, imposed on a finite grid, keeps the designated set out of the cells whose target region violates the hard constraint.
\end{enumerate}

\subsection{Related work}\label{sec:related}

\paragraph{Nonconvex constrained and minimax optimization}
A standard way to handle nonconvex functional constraints is to solve a sequence of strongly convex subproblems, obtained by adding a quadratic term to the weakly convex objective and constraints~\cite{ma2020quadratically,boob2023stochastic} or to a penalty function~\cite{lin2022complexity}.
Augmented Lagrangian methods keep the multipliers as variables, which Zhu and Li~\cite{zhu2026nonconvex} confine to a compact set.
The constrained problem is then a minimax problem that is nonconvex in the primal variable and concave in the multipliers, for which gradient descent--ascent with two time scales finds stationary points~\cite{lin2020gradient}.
Our method combines these ideas, with bounded multipliers, a proximal term that makes each step strongly convex, and gradient descent--ascent to solve the step.
It differs in replacing the entropy by a convex majorizer, as in majorize--minimize methods~\cite{mairal2015incremental}, so that the proximal term only has to dominate the curvature of the constraints and of the parametrization.

\paragraph{Distributional robustness and chance constraints}
Wasserstein distributionally robust optimization protects a decision against every distribution within a given transport distance of a reference, and strong duality reduces the worst case to perturbations of individual points~\cite{mohajerin2018data,blanchet2019quantifying,gao2023distributionally}.
For chance constraints over Wasserstein balls, Chen et al.~\cite{chen2018chance} give an exact reformulation as a mixed-integer conic program, and Xie~\cite{xie2021chance} shows the equivalence to a constraint on the conditional value-at-risk (CVaR)~\cite{rockafellar2000optimization}.
We use the CVaR as Nemirovski and Shapiro~\cite{nemirovski2006convex} do, as a convex approximation of the chance constraint, but for the image of a map.
Less attention has gone to the worst-case distribution as an object to sample from.
Sinha et al.~\cite{sinha2018certifying} perturb each training sample separately, whereas Xu et al.~\cite{xu2024flow} and Cheng et al.~\cite{cheng2025worst} learn transport maps that extend to new samples, the latter by gradient descent--ascent in $L^2(P)$ with a network fitted to the particles.
Abdollahpoorrostam et al.~\cite{abdollahpoorrostam2026brenier} show that the optimal maps are cyclically monotone, and parametrize them as gradients of input-convex networks.
In these works the map maximizes a loss, whereas ours must satisfy chance and hard constraints, and a cyclically monotone map may be unable to meet a hard constraint on individual inputs.
Moreover, the analysis of Cheng et al.\ leaves out the network, whereas ours is carried out in the parameters and applies to the map we compute.

\paragraph{Optimal transport maps}
For the quadratic cost, the optimal map from a distribution with a density to a given target is the gradient of a convex function~\cite{brenier1991}.
This structure underlies the parametrization of transport maps by input-convex networks~\cite{amos2017input,makkuva2020optimal} and the theory of their estimation from $n$ samples, where the rate $n^{-2/d}$ is optimal for Lipschitz maps~\cite{hutter2021minimax,manole2024plugin}.
Optimality over all maps is therefore a nonparametric question out of sample, so we compare only with the best map in a parametric family.
The optimal map may also tear when the target splits into separate regions~\cite{kitagawa2019free}, which motivates our piecewise maps.
In these works the target is given, whereas we only constrain it.
Closest to our setting in this respect, Hu and Tabak~\cite{hu2026constrained} minimize the Wasserstein distance to a prior under expectation constraints, which involve only the law of the transported samples, whereas our hard constraint prescribes where designated inputs go and therefore requires the map.

\paragraph{Entropy and generative models}
Entropic regularization usually acts on the coupling, in optimal transport~\cite{cuturi2013sinkhorn} and in its distributionally robust counterpart~\cite{wang2021sinkhorn,azizian2023regularization}, which replaces the map by a kernel.
We instead keep the map and regularize the entropy of its image.
Without constraints, our objective minimized over all maps is one step of the scheme of Jordan, Kinderlehrer, and Otto~\cite{jordan1998variational}, and its volume term is the one in the log-likelihood of normalizing flows~\cite{papamakarios2021normalizing}, a connection that has been used to train flow networks block by block~\cite{xu2023normalizing,cheng2024convergence}.
The entropy is convex along generalized geodesics~\cite{mccann1997convexity,ags2008}, that is, on gradients of convex functions, but our maps are not of this form, so we rely on the area formula~\cite{evans2015measure} and the inequality of Ostrowski and Taussky~\cite{ostrowski1951} instead.
Constrained generative models enforce constraints on their samples, through projections~\cite{christopher2024constrained}, a landing mechanism~\cite{jeon2026landing}, a map from the constraint set to a ball~\cite{li2026gauge}, or dual variables that evolve with the samples~\cite{kurtz2026lagrangian}.
These methods modify the sampler, whereas we leave the process that generates the samples unchanged and keep each sample close to where it started.
Recently, drifting models~\cite{deng2026drifting} also learn a single map, but toward the data distribution, with no displacement cost and no constraints.

\vspace{.1in}
The rest of the paper is organized as follows. \Sec\ref{sec:problem} states the problem and the assumptions, and derives the convex majorizer of the entropy.
\Sec\ref{sec:convergence} presents the algorithm and its convergence to stationary points, and \Sec\ref{sec:global} treats the convex case, where it finds a global solution.
\Sec\ref{sec:inj} shows how to obtain an injective map, \Sec\ref{sec:oos} gives the margins that guarantee the constraints out of sample, and \Sec\ref{sec:cells} describes how to choose the cells.
\Sec\ref{sec:numerics} reports the experiments, and \Sec\ref{sec:discussion} concludes.
All proofs are in Appendix~\ref{app:proofs}.

\section{Problem formulation}\label{sec:problem}

We first state the constrained transport problem in its exact form, and then turn it into a problem over parametrized maps that gradient-based methods can solve, with surrogates wherever they are needed.

\subsection{The constrained transport problem}\label{sec:exact}

Let $P$ be a probability distribution on $\reals^d$, for instance the output distribution of a pretrained generative model, and let $X\sim P$.
We seek a transport map $T$ that maps samples of $P$ to samples satisfying prescribed safety and feasibility constraints, while keeping the transported distribution $T_\#P$, the law of $T(X)$, as close as possible to $P$.
We make the following assumption about $P$ and the samples.

\begin{assumption}[Data]\label{ass:data}
The distribution $P$ is supported on a compact set $\X$ and has a density $p$ with $\Expect|\log p(X)|<\infty$.
The samples $X_1,\ldots,X_n$ are independent and have distribution $P$.
\end{assumption}

We require $T_\#P$ to satisfy a population-level chance constraint, and the images of a designated set of inputs to satisfy a pointwise hard constraint.
Specifically, let $\Omega\subseteq\reals^d$ be a measurable target set, let $\delta\in(0,1)$ be the allowed violation probability, let $\I\subseteq\X$ be a compact designated set, and let $g:\reals^d\to\reals$ describe the hard constraint.
Consider the problem
\begin{equation}\label{eq:exact}
	\begin{array}{ll}
		\text{minimize} & \Expect\|T(X)-X\|_2^2\\
		\text{subject to} & \Prob\{T(X)\in\Omega\}\ge1-\delta,\\
		& g(T(x))\le0\quad\text{for $x\in\I$},
	\end{array}
\end{equation}
where the map $T$ is the optimization variable.
The chance constraint bounds the probability that a transported sample misses the target set, while the hard constraint must hold at every point of $\I$ without exception.
We call the objective the \emph{displacement}.
Since $(\mathrm{id},T)_\#P$ is a coupling of $P$ and $T_\#P$, the displacement is at least $W_2^2(P,T_\#P)$, with equality when $T$ is an optimal transport map from $P$ to $T_\#P$.
A feasible map with a small displacement therefore keeps $T_\#P$ close to $P$ in the Wasserstein metric.

\subsection{Why not Brenier maps?}\label{sec:brenier}

By Brenier's theorem~\cite{brenier1991}, since $P$ has a density, the optimal coupling from $P$ to any target distribution is induced by a unique map, the \emph{Brenier map}, which is the gradient of a convex function.
When $T$ is the Brenier map to its own law, the displacement of $T$ is equivalent to $W_2^2(P,T_\#P)$. Restricting the maps to gradients of convex potentials, as Abdollahpoorrostam et al.~\cite{abdollahpoorrostam2026brenier} do for adversarial training, would therefore make $W_2^2(P,T_\#P)$ the objective.
We do not make this restriction, however, because our hard constraint is a constraint on the map and not on its law.
The Brenier map to a given law moves the mass that is cheapest to move, whereas the hard constraint says which mass {\it must} move, so minimizing the displacement is no longer equivalent to minimizing the Wasserstein distance.

We illustrate this conflict in
Figure~\ref{fig:brenier}, with $P$ uniform on $[0,2]$, $\I=[0,1]$, $g(y)=3-y$, and no chance constraint.
The map that sends $[0,1]$ to $3$ and leaves $[1,2]$ in place solves~\eqref{eq:exact} with displacement $\frac{19}6$, and it is not a Brenier map, since it jumps down at $x=1$.
The Brenier map to the same law moves $[1,2]$ to $3$ instead, at the smaller cost $\frac53$, but it is infeasible.
A feasible nondecreasing map must send all of $[0,2]$ past $3$, so the best feasible Brenier map is the constant $3$, which costs $\frac{13}3$, a larger displacement, and also collapses $P$ onto a point.

\begin{figure}[t]
\centering
\newcommand{\brenieraxes}{%
  \fill[green!12] (3,0) rectangle (3.6,1);
  \node[green!40!black] at (3.3,0.5) {$\{g\le0\}$};
  \draw[->] (-0.25,0) -- (-0.25,1.15) node[above] {$t$};
  \node[left] at (-0.25,0) {$0$};
  \node[left] at (-0.25,1) {$1$};
  \draw[->] (-0.25,0) -- (3.75,0) node[right] {$x$};
  \draw[gray!60] (-0.25,1) -- (3.6,1);
  \foreach \k in {0,1,2,3} {\draw (\k,0) -- (\k,-0.03) node[below] {$\k$};}
  \draw[teal,line width=2pt] (0,-0.2) -- (1,-0.2) node[midway,below] {$\I$};
}
\begin{minipage}[t]{0.32\textwidth}
\centering
\begin{tikzpicture}[x=1.05cm,y=2cm,font=\footnotesize]
\brenieraxes
\foreach \x in {0.1,0.3,0.5,0.7,0.9} {\draw[teal,thick] (\x,0) -- (3,1);}
\foreach \x in {1.1,1.3,1.5,1.7,1.9} {\draw[orange!90!black,thick] (\x,0) -- (\x,1);}
\fill[teal] (3,1) circle (1.5pt);
\end{tikzpicture}

\small (a) Solution of~\eqref{eq:exact}, not Brenier. Displacement $\frac{19}6$.
\end{minipage}\hfill
\begin{minipage}[t]{0.32\textwidth}
\centering
\begin{tikzpicture}[x=1.05cm,y=2cm,font=\footnotesize]
\brenieraxes
\foreach \x in {0.1,0.3,0.5,0.7,0.9} {\draw[teal,thick] (\x,0) -- (\x+1,1);
  \draw[red,thick] (\x+0.95,0.95) -- (\x+1.05,1.05) (\x+0.95,1.05) -- (\x+1.05,0.95);}
\foreach \x in {1.1,1.3,1.5,1.7,1.9} {\draw[orange!90!black,thick] (\x,0) -- (3,1);}
\fill[orange!90!black] (3,1) circle (1.5pt);
\end{tikzpicture}

\small (b) Brenier map to the same law. Infeasible, displacement $\frac53$.
\end{minipage}\hfill
\begin{minipage}[t]{0.32\textwidth}
\centering
\begin{tikzpicture}[x=1.05cm,y=2cm,font=\footnotesize]
\brenieraxes
\foreach \x in {0.1,0.3,0.5,0.7,0.9} {\draw[teal,thick] (\x,0) -- (3,1);}
\foreach \x in {1.1,1.3,1.5,1.7,1.9} {\draw[orange!90!black,thick] (\x,0) -- (3,1);}
\fill[teal] (3,1) circle (1.5pt);
\end{tikzpicture}

\small (c) Best feasible Brenier map.\\ Displacement $\frac{13}3$, collapses $P$.
\end{minipage}
\caption{The hard constraint against Brenier maps, for $P$ uniform on $[0,2]$ and the designated samples $\I=[0,1]$ (teal) required to end in $\{g\le0\}=[3,\infty)$.
Each line is the straight path of a sample from $x$ at time $0$ to $T(x)$ at time $1$.
(a)~The solution of~\eqref{eq:exact} moves the designated samples and nothing else.
(b)~The Brenier map to the same law moves the closer samples instead and violates the constraint at every designated sample (crosses).
(c)~A feasible map that is nondecreasing must move every sample past $3$.}
\label{fig:brenier}
\end{figure}

We therefore keep the displacement as our objective, which penalizes each sample for its own movement, and we let the map tear across cells, as the solution above does at $x=1$, which no monotone map can do.
Within a cell, however, monotonicity is a mild requirement, and when each piece is strongly monotone, \Sec\ref{sec:inj} recovers what Brenier maps would have provided, such as an injective map whose straight paths do not cross within a piece, without requiring the pieces to be gradients.
Furthermore, we do not exclude gradients of convex potentials entirely, as we make use of them in \Sec\ref{sec:global}, for the special case in which the problem is convex.

\subsection{A smooth surrogate}\label{sec:surrogate}

As stated, problem~\eqref{eq:exact} is not suited to gradient-based computation, so we modify it, beginning with the chance constraint.
The chance constraint is equivalent to $\Expect h_{\mathrm{ind}}(T(X))\le0$, where $h_{\mathrm{ind}}(y)=\ones_{\{y\notin\Omega\}}-\delta$ is the exact pointwise violation function.
This function is discontinuous, and its gradient vanishes almost everywhere, so gradient-based methods need a differentiable surrogate.
We build one from the CVaR, with the target set written as $\Omega=\{y\mid h_\Omega(y)\le0\}$.
The CVaR constraint
\[
\cvar_\delta\bigl(h_\Omega(T(X))\bigr)\le0,
\qquad
\cvar_\delta(U)=\inf_{\tau\in\reals}\bigl\{\tau+\delta^{-1}\Expect(U-\tau)_+\bigr\},
\]
implies the chance constraint, but it is not smooth because of the positive part $(\cdot)_+$.
Any fixed $\tau$ gives an upper bound on the CVaR, and smoothing $(\cdot)_+$ with a temperature $\zeta>0$ then gives the surrogate
\begin{equation}\label{eq:surrogate}
h(y)=\tau+\delta^{-1}\zeta\log\bigl(1+e^{(h_\Omega(y)-\tau)/\zeta}\bigr)\ge\tau+\delta^{-1}\bigl(h_\Omega(y)-\tau\bigr)_+,
\end{equation}
so that $\Expect h(T(X))\le0$ implies $\cvar_\delta(h_\Omega(T(X)))\le0$, and hence $\Prob\{T(X)\notin\Omega\}\le\delta$.
The level $\tau$ may also be optimized with the map, as an additional parameter, since $h$ is smooth with bounded derivatives in $(y,\tau)$, and jointly convex when $h_\Omega$ is convex.
A smaller temperature makes the surrogate tighter but more sharply curved, which forces smaller step sizes in the algorithm to come.

The surrogate is conservative for two reasons. First, the CVaR
constraint is stricter than the chance constraint, since it requires
$h_\Omega(T(X))$ to be nonpositive on average over the worst
$\delta$ fraction of the samples, and therefore accounts for the
magnitude of the violations and not only their frequency
\cite{nemirovski2006convex}. This is desirable when large violations
are costly, but it may require a larger displacement. Second, the
surrogate \eqref{eq:surrogate} is an upper bound on the CVaR, because
$\tau$ is fixed and the positive part is smoothed. This second gap can
be made arbitrarily small, since optimizing over $\tau$ recovers the
CVaR up to the smoothing error, which is at most
$\delta^{-1}\zeta\log 2$.
Throughout this work, $h$ may be any smooth function for which $\Expect h(T(X))\le0$ implies the chance constraint, and we assume that both constraint functions have bounded curvature, without requiring them to be convex.

\begin{assumption}[Constraints]\label{ass:constraints}
Every distribution $Q$ on $\reals^d$ with $\int|h|\,dQ<\infty$ and $\int h\,dQ\le0$ satisfies $Q(\Omega)\ge1-\delta$.
The functions $h$ and $g$ are twice continuously differentiable, and there are nonnegative constants $M_h$, $M_g$, $\ell_h$, $\ell_g$, $\rho_h$, and $\rho_g$ such that for all $y\in\reals^d$,
\[
\|\nabla h(y)\|_2\le M_h,
\qquad
\|\nabla^2h(y)\|_2\le\ell_h,
\qquad
\nabla^2h(y)\succeq-\rho_hI,
\]
\[
\|\nabla g(y)\|_2\le M_g,
\qquad
\|\nabla^2g(y)\|_2\le\ell_g,
\qquad
\nabla^2g(y)\succeq-\rho_gI.
\]
\end{assumption}
The surrogate~\eqref{eq:surrogate} satisfies the first condition by construction, and the second when $h_\Omega$ has bounded first and second derivatives, and it is convex whenever $h_\Omega$ is.
Our first-order method in Section~\ref{sec:convergence} needs these derivative bounds to choose its step sizes, since the gradient bounds control how fast the constraint values change with the map, the Hessian bounds how fast their gradients change, and the curvature bounds how much the constraints can work against the convexity of the displacement.
The constants $\rho_h$ and $\rho_g$ measure how far the constraints are from convex, and they vanish when $h$ and $g$ are convex.

\subsection{Piecewise Lipschitz maps}\label{sec:maps}

The surrogate makes the constraints smooth functions of the images $T(x)$, but the map in~\eqref{eq:exact} is still an arbitrary measurable function.
Such a map cannot be computed, and its values at finitely many points, which are all that an algorithm sees, say nothing about its values in between.
A Lipschitz bound controls the map between points, but a continuous map cannot cleanly send a connected set onto separated regions.
We therefore let the map be Lipschitz on each of finitely many fixed regions of $\X$, the cells, and allow it to jump between them.

\begin{definition}[Piecewise Lipschitz map]\label{def:pl}
Let $C_1,\ldots,C_J$ be Borel sets that partition $\X$, the \emph{cells}, and let $b\ge0$.
A map $T:\X\to\reals^d$ is \emph{piecewise $b$-Lipschitz} with these cells if there are $b$-Lipschitz maps $T_1,\ldots,T_J:\reals^d\to\reals^d$, the \emph{pieces}, with $T(x)=T_j(x)$ for $x\in C_j$. A map $S:\reals^d\to\reals^d$ is \emph{$b$-Lipschitz} if $\|S(x)-S(x')\|_2\le b\|x-x'\|_2$ for all $x,x'\in\reals^d$.
\end{definition}

With more than one cell, the map can tear across the cell boundaries, and send points to separate target regions.
The cells need not be connected, since each piece is Lipschitz on all of $\reals^d$.
We fix the cells in advance, which keeps the map smooth in its parameters and the majorizer of Proposition~\ref{prop:mm} convex.
\Sec\ref{sec:cells} describes how we choose them, and how they interact with the hard and chance constraints.

A piecewise Lipschitz map is still an infinite-dimensional object, so to compute it we choose it from a parametrized family.
We work in $L^2(P)=L^2(P;\reals^d)$, with inner product $\langle U,W\rangle=\Expect U(X)^TW(X)$ and norm $\|\cdot\|$.
This space contains the piecewise Lipschitz maps, as they are bounded on the compact set $\X$.
From here on, the family $\{T_\theta\mid\theta\in\Theta\}$ consists of piecewise $b$-Lipschitz maps with fixed cells, indexed by parameters $\theta$ in a set $\Theta\subset\reals^{n_\theta}$, and we write $T_{\theta,j}$ for the pieces of $T_\theta$.
We require neither the family to be convex nor $\theta\mapsto T_\theta$ to be linear, only that the map and its derivative depend smoothly on the parameters.
We write $DT(x)\in\reals^{d\times d}$ for the derivative of a map $T$ at $x$, that is, its Jacobian matrix, whose $(i,j)$ entry is the derivative of the $i$th component of $T$ in $x_j$.
For derivatives in the parameters, we write $\partial_\theta$ and $\partial_\theta^2$, with $\partial_\theta T_{\theta,j}(x)[w]$ and $\partial_\theta^2T_{\theta,j}(x)[w,w]$ the first and second derivatives of $\theta\mapsto T_{\theta,j}(x)$ along the direction $w\in\reals^{n_\theta}$, and likewise for $DT_{\theta,j}(x)$.

\begin{assumption}[Parametrization]\label{ass:param}
The set $\Theta$ is nonempty, convex, and compact, and the pieces $T_{\theta,j}$ are defined for all $\theta$ in an open convex set $\Theta'$ that contains $\Theta$.
For every $\theta\in\Theta'$ and every $j$, the piece $T_{\theta,j}$ is measurable.
For every $j$ and every $x\in C_j$, and every $x$ in a finite set $Z_j\subset\reals^d$ at which we impose the hard constraint on the piece, the maps $\theta\mapsto T_{\theta,j}(x)$ and $\theta\mapsto DT_{\theta,j}(x)$ are twice continuously differentiable on $\Theta'$.
There are constants $\chi_1>0$ and $\chi_0,\chi_2,\chi_3\ge0$ such that for all $\theta\in\Theta'$, $w\in\reals^{n_\theta}$, $j$, and $x\in C_j$ or $x\in Z_j$,
\[
\|\partial_\theta T_{\theta,j}(x)[w]\|_2\le\chi_0\|w\|_2,
\qquad
\|\partial^2_\theta T_{\theta,j}(x)[w,w]\|_2\le\chi_2\|w\|_2^2,
\]
\[
\|\partial_\theta DT_{\theta,j}(x)[w]\|_2\le\chi_1\|w\|_2,
\qquad
\|\partial^2_\theta DT_{\theta,j}(x)[w,w]\|_2\le\chi_3\|w\|_2^2.
\]
\end{assumption}

The constants $\chi_0$ and $\chi_1$ bound how fast the map and its derivative change with the parameters, and $\chi_2$ and $\chi_3$ measure the curvature of the parametrization.
This assumption is needed for the convergence theory of \Sec\ref{sec:convergence}, and below we provide two families of maps satisfying them, the first linear and the second nonlinear in the parameters.

\begin{example}[Random features]\label{ex:rf}
Fix features $\sigma(a_k^Tx-c_k)$, $k=1,\ldots,n_f$, where $\sigma$ is the logistic function, $a_k\in\reals^d$ is nonzero, and $c_k\in\reals$.
Each piece has the form
\begin{equation}\label{eq:rf}
T_j(x)=B_jx+v_j+\sum_{k=1}^{n_f}u_{jk}\,\sigma(a_k^Tx-c_k),
\qquad
\|B_j\|_2+\frac14\sum_{k=1}^{n_f}\|a_k\|_2\|u_{jk}\|_2\le b,
\end{equation}
with parameters $B_j\in\reals^{d\times d}$ and $v_j,u_{jk}\in\reals^d$.
Since $0<\sigma'\le\frac14$, each piece is smooth and $b$-Lipschitz, with derivative $DT_j(x)=B_j+\sum_k\sigma'(a_k^Tx-c_k)\,u_{jk}a_k^T$, which need not be symmetric.
The map is linear in the parameters, so it satisfies Assumption~\ref{ass:param} with $\chi_2=\chi_3=0$, and with a bound on the offsets $v_j$, the parameter set is convex and compact.
\end{example}

\begin{example}[Neural networks]\label{ex:mlp}
Let $\sigma:\reals\to\reals$ be three times continuously differentiable with $c_\sigma=\sup_t|\sigma'(t)|<\infty$, applied entrywise.
For instance, $c_\sigma=1$ for $\tanh$ and the softplus function, and $c_\sigma\approx1.10$ for the SiLU function $t/(1+e^{-t})$.
Each piece can be a network with $n_\ell$ layers,
\[
z_0=x,
\qquad
z_l=\sigma(W_{jl}z_{l-1}+v_{jl}),\quad l=1,\ldots,n_\ell-1,
\qquad
T_{\theta,j}(x)=W_{jn_\ell}z_{n_\ell-1}+v_{jn_\ell},
\]
with parameters in $\Theta=\{\theta\mid\|W_{jl}\|_2\le\bar w_l,\ \|v_{jl}\|_2\le\bar v_l\text{ for all }j,l\}$, which is convex and compact, and the pieces may also share layers.
Since $DT_{\theta,j}(x)=W_{jn_\ell}\Sigma_{n_\ell-1}W_{j,n_\ell-1}\cdots\Sigma_1W_{j1}$, where $\Sigma_l$ is diagonal with entries in $[-c_\sigma,c_\sigma]$, each piece is $b$-Lipschitz with $b=c_\sigma^{n_\ell-1}\bar w_1\cdots\bar w_{n_\ell}$.
Because $\sigma$ is three times continuously differentiable, the derivatives in Assumption~\ref{ass:param} are continuous, and hence bounded, on $\overline{\Theta'}\times\X$ for any bounded $\Theta'$.
We note that networks with the ReLU activation are piecewise Lipschitz, but their derivative is not continuous, so they do not satisfy the assumption.
\end{example}

\subsection{Entropy of the image}\label{sec:entropyimage}

The surrogate and the family make the problem computable, but they do not keep the map from compressing mass.
For instance, the projection onto a closed convex set is $1$-Lipschitz, yet it collapses the mass outside the set onto its boundary, and $T_\#P$ has no density.

\begin{proposition}[Collapse onto the boundary]\label{prop:collapse}
Let Assumption~\ref{ass:data} hold, let $\Omega$ and $\{g\le0\}$ be closed, with boundaries of Lebesgue measure zero, and let $P(\Omega)<1-\delta$.
Then every solution $T$ of~\eqref{eq:exact} satisfies $T_\#P(\partial\Omega\cup\partial\{g\le0\})\ge1-\delta-P(\Omega)>0$, so $T_\#P$ has no density.
\end{proposition}

We now rule this out by penalizing the divergence of $T_\#P$ from a reference measure, which is infinite when $T_\#P$ has no density.
Let $R$ be a measure on $\reals^d$ with density $e^{-V}$, the \emph{reference}, where $V:\reals^d\to\reals\cup\{+\infty\}$.
For a distribution $Q$ on $\reals^d$ with density $q$,
\[
\KL(Q\,\|\,R)=\int q(y)\log q(y)\,dy+\int V(y)\,q(y)\,dy,
\]
and $\KL(Q\,\|\,R)=+\infty$ if $Q$ has no density.
The first term is minus the differential entropy of $Q$, and it decreases as $Q$ spreads out.
The second increases as $Q$ puts mass where $R$ has little, so the reference says where the mass may spread to.
Two references are typically used.
If $R$ is the Lebesgue measure, then $V=0$ and only the first term remains, so the divergence only rewards spread.
If $R$ is Gaussian with mean $y_0$ and covariance $\nu^{-1}I$ for some $\nu>0$, then $V(y)=\frac\nu2\|y-y_0\|_2^2$ plus a constant, which pulls the images toward $y_0$.
For any reference $R$, we call $\mathcal E(T)=\KL(T_\#P\,\|\,R)$ the \emph{entropy} of the map $T$.
We say that $V$ is $\nu$-convex, for $\nu\ge0$, if $V-\frac\nu2\|\cdot\|_2^2$ is convex, and we make the following assumption.

\begin{assumption}[Reference]\label{ass:ref}
The potential $V$ is lower semicontinuous and $\nu$-convex for some $\nu\ge0$.
It is twice continuously differentiable, with $\nabla^2V\preceq\ell_VI$ for some $\ell_V\ge0$, on an open set that contains $T_{\theta,j}(x)$ for all $\theta\in\Theta$, all $j$, and all $x\in\X$.
\end{assumption}

Both references above satisfy it, the Lebesgue measure with $\nu=\ell_V=0$ and the Gaussian one with $\ell_V=\nu$.
It also allows references whose density vanishes away from the images of the pieces, where $V=+\infty$.
Now, combining the surrogate, the family, the cells, and the entropy, we arrive at the problem
\begin{equation*}\label{eq:ct}\tag{CT}
	\begin{array}{ll}
		\text{minimize} & \Expect\|T_\theta(X)-X\|_2^2+\xi\,\mathcal E(T_\theta)\\
		\text{subject to} & \Expect h(T_\theta(X))\le-\epsilon_h,\\
		& g(T_{\theta,j}(z))\le-\epsilon_g\quad\text{for every $j$ and every $z\in Z_j$},\\
		& \theta\in\Theta,
	\end{array}
\end{equation*}
where the parameter $\theta$ is the optimization variable, and $P$, $\I$, $h$, $g$, $R$, the family $\{T_\theta\}$, the sets $Z_j$, margins $\epsilon_h\ge0$ and $\epsilon_g\ge0$, and the entropy weight $\xi\ge0$ are problem data.
Note that the hard constraint is now imposed on each piece $T_{\theta,j}$ at the points of $Z_j$, and in practice the chance constraint is imposed with an empirical distribution in place of $P$.
The margins account for these approximations, and \Sec\ref{sec:oos} shows how to choose them.
To constrain each piece to map into a convex part of $\Omega$ and of $\{g\le0\}$, which may simplify the problem, we can also replace $g$ at the points of $Z_j$ by $g_j$ with $\{g_j\le0\}\subseteq\{g\le0\}$, and $h$ on $C_j$ by $h_j$ built as in~\eqref{eq:surrogate} with $\{h_{\Omega_j}\le0\}\subseteq\Omega$ and a common $\tau$.
The argument after~\eqref{eq:surrogate} applies on each cell with $h_{\Omega_j}$ in place of $h_\Omega$, so these functions still imply the chance constraint.
We assume that they satisfy the derivative bounds of Assumption~\ref{ass:constraints} with the same constants.

\subsection{A convex majorizer of the entropy}\label{sec:majorizer}

The entropy is the only term of~\eqref{eq:ct} that depends on the map through its image as a whole, rather than through the values $T(x)$.
To enable a data-driven formulation, we now obtain a convex surrogate for this entropy, which our algorithm minimizes in its place.

To see which part of the entropy a first-order method cannot compute, we first split it into terms with separate roles.
Note that the derivative of a piecewise Lipschitz map is that of the active piece, $DT(x)=DT_j(x)$ for $x\in C_j$, which exists almost everywhere by Rademacher's theorem~\cite[Theorem~3.2]{evans2015measure} and satisfies $\|DT(x)\|_2\le b$.
\begin{proposition}[Entropy of the image]\label{prop:ent}
Let Assumptions~\ref{ass:data} and~\ref{ass:ref} hold, and let $T$ be piecewise Lipschitz.
Then $T_\#P$ has a density if and only if $\det DT(X)\ne0$ almost surely, and in that case
\begin{align*}
\mathcal E(T)&=\mathcal S(T)+H(X\mid T(X)),\\
\mathcal S(T)&=\Expect\log p(X)-\Expect\log|\det DT(X)|+\Expect V(T(X)),
\end{align*}
where $H(X\mid T(X))\ge0$ is the entropy of the conditional distribution of $X$ given $T(X)$, which is supported on the preimages of $T(X)$.
It vanishes if and only if $T$ is injective on a set of full $P$-measure.
If $\det DT(X)=0$ with positive probability, then $\mathcal E(T)=+\infty$.
\end{proposition}

The formula for $\mathcal E(T)$ is known when the pieces are injective and $\det DT(X)\ne0$ almost surely~\cite[Ch.~2]{geiger2018information}, and the proposition extends it to general Lipschitz pieces.
The \emph{volume term} $-\Expect\log|\det DT(X)|$ accounts for how $T$ stretches space, being negative where $T$ expands, positive where it compresses, and $+\infty$ if it collapses a set of positive measure onto a null set.
The \emph{potential} $\Expect V(T(X))$ is the only term that involves the reference, and it penalizes images that land where the reference has little mass.
The \emph{entropy of the preimage} $H(X\mid T(X))$ accounts for overlap, since where $T$ maps two regions onto the same set, their densities add and the image is more concentrated than the volume term accounts for.

Of these terms, only the entropy of the preimage depends on the global structure of the map rather than on its derivative.
Evaluating it requires knowing which points of the domain share an image, which neither the samples nor the derivative reveal, so we drop it and work with $\mathcal S\le\mathcal E$ in place of $\mathcal E$.
Both are $+\infty$ when $\det DT(X)=0$ with positive probability, so $\mathcal S$ still forbids the map from collapsing mass onto a null set.
For injective maps they are equivalent, and \Sec\ref{sec:inj} gives conditions, checkable on finite grids, under which the map is injective, so that the algorithm minimizes $\mathcal E$ and not a lower bound of it.

To work with $\mathcal S$, we observe that the function $-\log\det$ is convex on symmetric positive definite matrices, but the derivative of a map need not be symmetric.
Replacing $DT$ by its symmetric part gives an upper bound on the volume term, but one that is loose, or infinite, when $DT$ is far from symmetric.
We therefore apply this bound to the derivative relative to a fixed map, which we call the \emph{anchor}, and the bound is then tight at the anchor.
For a piecewise Lipschitz anchor $\hat T$ with $\mathcal S(\hat T)<\infty$, let
\[
\mathcal S_{\hat T}(T)=\Expect\log p(X)-\Expect\log|\det D\hat T(X)|-\Expect\log\det\sym\bigl(D\hat T(X)^{-1}DT(X)\bigr)+\Expect V(T(X)),
\]
where $\sym M=\frac12(M+M^T)$, and $-\log\det M=+\infty$ if $M$ is not positive definite.
The following proposition shows that $\mathcal S_{\hat T}$ lies above $\mathcal S$, touches it at the anchor, and is convex in the map.

\begin{proposition}[Entropy majorizer]\label{prop:mm}
Let Assumptions~\ref{ass:data} and~\ref{ass:ref} hold, and let $\hat T$ be piecewise Lipschitz with $\mathcal S(\hat T)<\infty$.
\begin{enumerate}
\item[(a)] For every piecewise Lipschitz map $T$, $\mathcal S(T)\le\mathcal S_{\hat T}(T)$, with equality at $T=\hat T$.
\item[(b)] On every convex set of piecewise Lipschitz maps with fixed cells, given by their pieces, $\mathcal S_{\hat T}-\frac\nu2\|\cdot\|^2$ is convex.
\end{enumerate}
\end{proposition}

Replacing $\mathcal S$ by the majorizer anchored at the current map, and moving the anchor to the minimizer, therefore makes the objective of each step convex in the map while still decreasing the objective with $\mathcal S$, which is the majorize--minimize method we use.

\section{Algorithm and convergence}\label{sec:convergence}
As given above, we solve our problem with a majorize--minimize method, whose majorizer is convex in the map.
To ensure convexity in the parameters, however, our algorithm also involves a proximal term and a trust region, and we solve each step by projected gradient descent--ascent on its Lagrangian.

Our algorithm therefore has two loops.
The outer loop produces the parameters $\theta^0,\theta^1,\ldots$, the \emph{outer iterates}, each of which anchors the next step, and within step $k$ the inner loop produces the \emph{inner iterates} $\theta^{k,0},\theta^{k,1},\ldots$, which start at $\theta^k$ and approach the solution of the step, which becomes $\theta^{k+1}$.

In this section, we describe this algorithm in detail and prove its convergence to a stationary point.
Note that in practice, we run it on the samples $X_1,\ldots,X_n$, with their empirical distribution in place of $P$.
This distribution has no density, so it does not satisfy Assumption~\ref{ass:data}, but the density enters the algorithm and its analysis only through the constant $\Expect\log p(X)$ in $\mathcal S$, which does not depend on the map.
We can therefore replace this constant by any finite number, and the results of this section and the next hold for the empirical distribution as well.

\subsection{The algorithm}\label{sec:algorithm}

In each step of our algorithm, we replace $\mathcal S$ by its majorizer anchored at the current map $T^k=T_{\theta^k}$, which is convex in the map.
In the parameters, however, the majorizer is only weakly convex when the family is nonlinear, and the constraint terms are likewise only weakly convex when $h$ and $g$ are nonconvex.
We therefore add a proximal term $\frac{\hat\rho}2\|\theta-\theta^k\|_2^2$ with $\hat\rho>0$ to the objective, which makes the step strongly convex in $\theta$ once $\hat\rho$ exceeds the negative curvature of the nonlinear mappings and constraints.

We formulate the following Lagrangian, with a scalar multiplier $\lambda$ for the chance constraint and a multiplier $\alpha_{jz}$ for the hard constraint at each point $z\in Z_j$, and we write $\mathcal Z$ for the set of these pairs $(j,z)$ and $|\mathcal Z|$ for their number.
We bound $\lambda$ by $\Lambda$ and the total mass of $\alpha$ by $A$, so that $\beta=(\lambda,\alpha)$ ranges over the compact set
\[
\mathcal K=\Bigl\{(\lambda,\alpha)\in\reals\times\reals^{\mathcal Z}\Bigm|0\le\lambda\le\Lambda,\ \alpha\ge0,\ \textstyle\sum_{(j,z)\in\mathcal Z}\alpha_{jz}\le A\Bigr\},
\]
with the norm $\|\beta\|^2=\lambda^2+\|\alpha\|_2^2$.
Bounding the total mass of $\alpha$ rather than each entry keeps the curvature that the hard constraint adds to the Lagrangian independent of the number of points in the sets $Z_j$.
With the constraint values $c(T)=\bigl(\Expect h(T(X))+\epsilon_h,\,(g(T_j(z))+\epsilon_g)_{(j,z)\in\mathcal Z}\bigr)$, which depend on the map through its pieces, the Lagrangian of the step at $\theta^k$ is
\[
f^k_\beta(\theta)=\Expect\|T_\theta(X)-X\|_2^2+\xi\mathcal S_{T^k}(T_\theta)+\langle\beta,c(T_\theta)\rangle+\frac{\hat\rho}2\|\theta-\theta^k\|_2^2.
\]
Because the multipliers are bounded, the maximum of $f^k_\beta$ over $\mathcal K$ is
\[
\mathcal M_k(\theta)=\max_{\beta\in\mathcal K}f^k_\beta(\theta)=F(T_\theta)+\xi\mathcal S_{T^k}(T_\theta)+\frac{\hat\rho}2\|\theta-\theta^k\|_2^2,
\]
where
\[
F(T)=\Expect\|T(X)-X\|_2^2+\Lambda\bigl[\Expect h(T(X)){}+\epsilon_h\bigr]_++A\max_{(j,z)\in\mathcal Z}\bigl(g(T_j(z))+\epsilon_g\bigr)_+
\]
is a penalty function that equals the displacement at feasible maps and grows linearly with the constraint violations.
Through an inner loop, each step of our algorithm finds a minimizer of $\mathcal M_k$.
However, as $\mathcal M_k$ changes with $k$ through its anchor and its proximal center, we must measure progress across steps on a function that does not.
Without the majorizer and the proximal term, the penalty form of~\eqref{eq:ct} with $\mathcal S$ in place of $\mathcal E$ is
\[
\Phi(\theta)=F(T_\theta)+\xi\mathcal S(T_\theta),
\]
 with $\Phi(\theta)=+\infty$ for $\theta\notin\Theta$, and every step decreases it by Proposition~\ref{prop:mm}(a).
The function $\Phi$ is bounded below, since $F\ge0$, $\Expect\log p(X)$ is finite, $|\det DT_\theta|\le b^d$, and $V$ is bounded below on the compact set of images, and we let $\Phi_{\inf}=\inf\Phi$.

Throughout each inner loop, we restrict the iterates to a ball around the current outer iterate.
The reason, made precise in the proof of Theorem~\ref{thm:convexity}, is that the majorizer is weakly convex in the parameters only where the derivative of the map stays invertible, and a small enough ball keeps it so along the inner iterates, provided the derivative at the center of the ball is invertible with a margin, which we assume.

\begin{assumption}[Invertible derivative]\label{ass:iter}
Algorithm~\ref{alg:mm} is run with a $\Gamma>0$ for which every outer iterate $\theta^k$ lies in $\Theta_\Gamma=\{\theta\in\Theta\mid\|DT_\theta(X)^{-1}\|_2\le\Gamma\text{ almost surely}\}$.
\end{assumption}

The trust region about $\theta^k$ is then $U_k=\Theta\cap B(\theta^k,\delta_\Gamma)$, where $B(\theta^k,\delta_\Gamma)$ is the closed ball of radius $\delta_\Gamma=1/(2\Gamma\chi_1)$ about $\theta^k$.
When $P$ is the empirical distribution of the samples and $\xi>0$, Lemma~\ref{lem:gamma} shows that the assumption holds if $\Phi(\theta^0)$ is finite and the steps are solved accurately enough, with a $\Gamma$ that depends on $\Phi(\theta^0)$.
With $\xi=0$, the volume term, which is the only place where $\Gamma$ enters, is absent, so neither the assumption nor the trust region is needed for convergence, although the sign of $\det DT$ may then change from step to step.

In summary, each step of Algorithm~\ref{alg:mm} minimizes $\mathcal M_k$, anchored and centered at the current iterate, over $U_k$.
This is the saddle-point problem of minimizing $f^k_\beta(\theta)$ over $\theta\in U_k$ and maximizing it over $\beta\in\mathcal K$.
The inner loop solves it by projected gradient descent--ascent, a primal--dual method that combines a gradient step on the parameters with an ascent step on the multipliers along the constraint values $c(T_\theta)$.
The projection $\Pi_{\mathcal K}$ clips $\lambda$ to $[0,\Lambda]$ and projects $\alpha$ onto $\{\alpha\ge0,\ \sum\alpha_{jz}\le A\}$, which takes a sort of its entries, and $\Pi_{U_k}$ is the projection onto the convex set $U_k$.
Figure~\ref{fig:algorithm} illustrates the two loops.

\begin{figure}[t]
\centering
\begin{minipage}[t]{0.36\textwidth}
\centering
\begin{tikzpicture}[x=1.12cm,y=2.1cm,font=\footnotesize]
\draw[->] (-0.4,-0.3) -- (4.75,-0.3) node[below left] {$\theta$};
\draw[thick] plot[domain=0.22:4.6,samples=120,smooth] (\x,{0.12*(\x-4)^2+0.35*cos(1.6*\x r)});
\node[above] at (3.9,0.36) {$\Phi$};
\draw[teal,thick] plot[domain=0.3:1.65,samples=40,smooth] (\x,{1.7138-1.2417*(\x-0.5)+0.7*(\x-0.5)^2});
\node[teal,right] at (1.62,1.25) {$\mathcal M_0$};
\draw[orange!90!black,thick] plot[domain=0.85:2.54,samples=40,smooth] (\x,{0.6076-1.0739*(\x-1.387)+0.7*(\x-1.387)^2});
\node[orange!90!black,right] at (2.5,0.32) {$\mathcal M_1$};
\draw[densely dotted] (0.5,1.7138) -- (0.5,-0.3) (1.387,1.1632) -- (1.387,-0.3) (2.154,0.1957) -- (2.154,-0.3);
\fill (0.5,1.7138) circle (1.6pt) (1.387,0.6076) circle (1.6pt) (2.154,0.0750) circle (1.6pt);
\fill[teal] (1.387,1.1632) circle (1.6pt);
\fill[orange!90!black] (2.154,0.1957) circle (1.6pt);
\node[below] at (0.5,-0.3) {$\theta^0$};
\node[below] at (1.387,-0.3) {$\theta^1$};
\node[below] at (2.154,-0.3) {$\theta^2$};
\draw[teal,line width=2pt] (-0.4,-0.62) -- (1.65,-0.62) node[right] {$U_0$};
\draw[orange!90!black,line width=2pt] (0.237,-0.8) -- (2.537,-0.8) node[right] {$U_1$};
\end{tikzpicture}

\small (a) Steps of the outer loop.
\end{minipage}\hfill
\begin{minipage}[t]{0.62\textwidth}
\centering
\begin{tikzpicture}[x=1cm,y=1cm,font=\footnotesize,
  box/.style={draw,rounded corners=2pt,fill=white,align=center,inner sep=4pt}]
\node[box] (anchor) at (4.75,5.45) {Anchor the majorizer and the proximal term at $\theta^k$,\\ which gives $f^k_\beta$ and the trust region $U_k$};
\draw[rounded corners=3pt,fill=gray!10] (0,1.35) rectangle (9.5,4.45);
\node at (4.75,4.05) {Inner loop over $t$, for $\min_{\theta\in U_k}\max_{\beta\in\mathcal K}f^k_\beta(\theta)$};
\node[box,draw=teal] (desc) at (2.25,2.55) {Descent on the map\\[3pt] $\Pi_{U_k}\bigl(\theta^{k,t}-\eta\nabla f^k_{\beta^{k,t}}(\theta^{k,t})\bigr)$\\[3pt] large step $\eta$};
\node[box,draw=orange!90!black] (asc) at (7.25,2.55) {Ascent on the multipliers\\[3pt] $\Pi_{\mathcal K}\bigl(\beta^{k,t}+s\,c(T_{\theta^{k,t}})\bigr)$\\[3pt] small step $s$};
\draw[->,teal,thick] ([yshift=6pt]desc.east) -- node[above] {$\theta^{k,t}$} ([yshift=6pt]asc.west);
\draw[->,orange!90!black,thick] ([yshift=-6pt]asc.west) -- node[below] {$\beta^{k,t}$} ([yshift=-6pt]desc.east);
\node[box] (next) at (4.75,0.55) {Set $\theta^{k+1}=\theta^{k,t_k}$ and $\beta^{k+1}=\beta^{k,t_k}$};
\draw[->,thick] (anchor.south) -- (4.75,4.45);
\draw[->,thick] (4.75,1.35) -- (next.north);
\draw[->,thick] (next.east) -- (9.85,0.55) -- (9.85,5.45) -- (anchor.east);
\node[above] at (8.55,0.55) {$k\gets k+1$};
\end{tikzpicture}

\small (b) One step of the outer loop.
\end{minipage}
\caption{Algorithm~\ref{alg:mm}.
(a) Each step minimizes $\mathcal M_k$, which equals $\Phi$ at $\theta^k$ and lies above it elsewhere, over the trust region $U_k$ (bars), so $\Phi$ decreases at every step.
(b) The inner loop solves the step by gradient descent--ascent, where both updates use the current pair $(\theta^{k,t},\beta^{k,t})$.}
\label{fig:algorithm}
\end{figure}

\begin{algorithm}
\caption{Proximal majorize--minimize with projected gradient descent--ascent.}
\label{alg:mm}
\begin{algorithmic}[1]
\Require $\Gamma>0$, $\theta^0\in\Theta_\Gamma$, $\beta^0\in\mathcal K$, proximal parameter $\hat\rho$, step sizes $\eta$ and $s$, inner iteration counts $t_k$.
\For{$k=0,1,\ldots$}
\State Anchor the majorizer at $T^k=T_{\theta^k}$, center the proximal term at $\theta^k$, and set $U_k=\Theta\cap B(\theta^k,\delta_\Gamma)$, which define $f^k_\beta$.
\State $\theta^{k,0}\gets\theta^k$ and $\beta^{k,0}\gets\beta^k$.
\For{$t=0,1,\ldots,t_k-1$}
\State $\theta^{k,t+1}\gets\Pi_{U_k}\bigl(\theta^{k,t}-\eta\nabla f^k_{\beta^{k,t}}(\theta^{k,t})\bigr)$.
\State $\beta^{k,t+1}\gets\Pi_{\mathcal K}\bigl(\beta^{k,t}+s\,c(T_{\theta^{k,t}})\bigr)$.
\EndFor
\State $\theta^{k+1}\gets\theta^{k,t_k}$ and $\beta^{k+1}\gets\beta^{k,t_k}$.
\EndFor
\end{algorithmic}
\end{algorithm}

\subsection{Establishing convexity}\label{sec:convexity}

The majorizer makes the step at $\theta^k$ convex in the map, but we solve the step in the parameters, where a nonlinear family and nonconvex constraints can make it nonconvex again.
We now show that a large enough proximal parameter $\hat\rho$ makes the step strongly convex, and that the function it minimizes stays close to $\Phi$ near $\theta^k$.

\begin{theorem}[Strong convexity of the step]\label{thm:convexity}
Let Assumptions~\ref{ass:constraints}--\ref{ass:ref} hold, let $\theta^k\in\Theta_\Gamma$, and let $\hat\rho>\rho_\Theta$, with the constants $\rho_\Theta$ and $L_\gamma$ given in~\eqref{eq:constants} below.
\begin{enumerate}
\item[(a)] The step Lagrangian $f^k_\beta$, for every $\beta\in\mathcal K$, and the function $\mathcal M_k$ are strongly convex on $U_k$ with modulus $\hat\rho-\rho_\Theta$.
\item[(b)] The gap $\gamma_k(\theta)=\mathcal S_{T^k}(T_\theta)-\mathcal S(T_\theta)$ between the majorizer and $\mathcal S$ satisfies, for every $\theta\in U_k$,
\[
0\le\gamma_k(\theta)\le\frac{L_\gamma}2\|\theta-\theta^k\|_2^2,
\qquad
\|\nabla\gamma_k(\theta)\|_2\le L_\gamma\|\theta-\theta^k\|_2,
\]
and therefore $0\le\mathcal M_k(\theta)-\Phi(\theta)\le\frac{\hat\rho+\xi L_\gamma}2\|\theta-\theta^k\|_2^2$.
\end{enumerate}
\end{theorem}

By part~(a), each step has a unique solution, which the inner loop can approach at a known rate.
By part~(b), progress on $\mathcal M_k$ is also progress on $\Phi$, and the two functions agree to first order at $\theta^k$.
The constants are
\begin{equation}\label{eq:constants}
\begin{aligned}
\rho_\Theta&=\rho\chi_0^2+M_F\chi_2+A(\rho_g\chi_0^2+M_g\chi_2)+2\xi d\Gamma\chi_3,\\
L_\gamma&=8d\Gamma^2\chi_1^2+4d\Gamma\chi_3,
\end{aligned}
\end{equation}
where
\[
\rho=\max\{0,\Lambda\rho_h-2-\xi\nu\},
\qquad
M_F=\sup_{\theta\in\Theta}\bigl(2\|T_\theta-\mathrm{id}\|+\xi\|\nabla V\circ T_\theta\|\bigr)+\Lambda M_h.
\]
The number $\rho_\Theta$ bounds how nonconvex the step is without its proximal term.
The terms with $\rho$ and $\rho_g$ come from the nonconvexity of the constraints, and the terms with $\chi_2$ and $\chi_3$ come from the nonlinearity of the family.
When the constraints are convex and the family is linear in the parameters, $\rho_\Theta=0$, and any $\hat\rho>0$ suffices.

\subsection{Convergence of the outer loop}\label{sec:outer}

Since $\Phi$ is neither convex nor smooth, we first define what we mean by a stationary point.
We split $\Phi$ into a part $\Phi_0$ that contains the displacement, the penalties, and the potential, and the volume term,
\[
\Phi(\theta)=\Phi_0(\theta)+\xi\mathcal S^{\mathrm{vol}}(T_\theta),
\qquad
\mathcal S^{\mathrm{vol}}(T)=\Expect\log p(X)-\Expect\log|\det DT(X)|,
\]
where $\Phi_0(\theta)=F(T_\theta)+\xi\Expect V(T_\theta(X))$ for $\theta\in\Theta$ and $\Phi_0(\theta)=+\infty$ otherwise.
The part $\Phi_0$ is convex up to a quadratic term, and the volume term is differentiable where the derivative of the map is invertible with a bounded inverse, so we can define stationarity through a subgradient of the first and the gradient of the second.

\begin{definition}[Stationarity]\label{def:stationary}
Let Assumptions~\ref{ass:constraints}--\ref{ass:ref} hold.
For $\theta\in\Theta$, let $\partial\Phi_0(\theta)$ be the set of $u\in\reals^{n_\theta}$ with
\[
\Phi_0(\theta')\ge\Phi_0(\theta)+\langle u,\theta'-\theta\rangle+o(\|\theta'-\theta\|_2)
\qquad\text{as }\theta'\to\theta,
\]
which is the usual subdifferential when $\Phi_0$ is convex.
For $\theta\in\Theta_{\Gamma'}$ with $\Gamma'>0$, let
\[
\partial\Phi(\theta)=\partial\Phi_0(\theta)+\xi\nabla_\theta\mathcal S^{\mathrm{vol}}(T_\theta).
\]
We call such a $\theta$ \emph{stationary} if $0\in\partial\Phi(\theta)$.
\end{definition}

With the constants and the notion of stationarity in place, we now state what the outer loop achieves.
We assume in this section that each step is solved exactly, which the inner loop of \Sec\ref{sec:inner} approximates at a known rate, and we show that the outer loop then decreases $\Phi$, preserves the orientation of the map, that is, the sign of $\det DT$, and finds stationary points.

\begin{theorem}[Convergence of the outer loop]\label{thm:outer}
Let Assumptions~\ref{ass:constraints}--\ref{ass:ref} and~\ref{ass:iter} hold, let $\hat\rho>\max\{\rho_\Theta,\,8\Gamma^2\chi_1^2(\Phi(\theta^0)-\Phi_{\inf})\}$, and let $\theta^{k+1}$ be the minimizer of $\mathcal M_k$ over $U_k$ for every $k$.
\begin{enumerate}
\item[(a)] Every step decreases $\Phi$, with $\Phi(\theta^{k+1})\le\Phi(\theta^k)-\frac{\hat\rho}2\|\theta^{k+1}-\theta^k\|_2^2$, and preserves the sign of $\det DT^k(X)$ almost surely.
\item[(b)] The iterates approach stationarity at the rate $O(1/k)$, with
\[
\min_{1\le i\le k}\dist(0,\partial\Phi(\theta^i))^2\le\frac{2(\hat\rho+\xi L_\gamma)^2(\Phi(\theta^0)-\Phi_{\inf})}{\hat\rho k}
\qquad\text{for every }k\ge1.
\]
\item[(c)] If $\theta$ is stationary and $T_\theta$ is feasible for~\eqref{eq:ct}, then $\theta$ is a KKT point of~\eqref{eq:ct} with $\mathcal S$ in place of $\mathcal E$, with multipliers in $\mathcal K$.
\end{enumerate}
\end{theorem}

The condition $\hat\rho>\rho_\Theta$ makes each step strongly convex by Theorem~\ref{thm:convexity}, and the second term in the maximum keeps each iterate strictly inside the trust region.
Note that the proximal term does not need to dominate the nonconvexity of the entropy in the map, as the majorizer absorbs it.

The descent in part~(a) follows from the majorizer inequality, since $\mathcal M_k$ equals $\Phi$ at $\theta^k$ and lies above $\Phi$ plus the proximal term elsewhere.
The rate in part~(b) follows because each iterate is a stationary point of $\mathcal M_k$, whose subgradients differ from those of $\Phi$ by the proximal term and the gradient of the gap in Theorem~\ref{thm:convexity}(b), as for the first-order surrogates of Mairal~\cite{mairal2015incremental}, whose gap also has a Lipschitz gradient that vanishes at the anchor.
For the empirical distribution, part~(a) also means that the method, started from a map with $\det DT^0>0$ such as the identity, never reverses orientation at a sample, and \Sec\ref{sec:inj} extends this to the whole domain.
For the empirical distribution, Proposition~\ref{prop:limit} shows that the whole sequence $\theta^k$ also converges to a stationary point when the family and the constraints are built from standard functions, such as the logistic, $\tanh$, softplus, and SiLU activations, polynomials, and norms.

Theorem~\ref{thm:outer}(c) shows that a stationary point is a KKT point if it is also feasible, but while our penalties encourage feasibility, they do not guarantee it in general.
Under an additional condition on the constraints, however, every stationary point is feasible once the multiplier bounds $\Lambda$ and $A$ are large enough.

\begin{proposition}[Feasibility of stationary points]\label{prop:feasible}
Let Assumptions~\ref{ass:constraints}--\ref{ass:ref} hold, and let $\Gamma'>0$.
Suppose that there is $\varsigma>0$ such that at every $\theta\in\Theta_{\Gamma'}$ with $T_\theta$ infeasible, some direction into $\Theta$ decreases all violated and active constraints at a rate of at least $\varsigma$.
If $\Lambda$ and $A$ are large enough, then every stationary point in $\Theta_{\Gamma'}$ is feasible, and hence a KKT point by Theorem~\ref{thm:outer}(c).
\end{proposition}

The condition is a uniform Mangasarian--Fromovitz constraint qualification, under which the penalty is exact~\cite[Proposition~4.1]{dolgopolik2016unifying}.
We give an explicit threshold for $\Lambda$ and $A$ in the proof.

\subsection{Convergence of the inner loop}\label{sec:inner}

Theorem~\ref{thm:outer} assumed that each step is solved exactly, and we now show how fast the inner loop of Algorithm~\ref{alg:mm} approaches that solution.
The step at $\theta^k$ is the problem
\begin{equation}\label{eq:step}
	\begin{array}{ll}
		\text{minimize} & \Expect\|T_\theta(X)-X\|_2^2+\xi\,\mathcal S_{T^k}(T_\theta)+\frac{\hat\rho}2\|\theta-\theta^k\|_2^2\\
		\text{subject to} & \Expect h(T_\theta(X))\le-\epsilon_h,\\
		& g(T_{\theta,j}(z))\le-\epsilon_g\quad\text{for every $j$ and every $z\in Z_j$},\\
		& \theta\in U_k,
	\end{array}
\end{equation}
where the parameter $\theta$ is the optimization variable, and $\theta^k$ is fixed.
Its Lagrangian is $f^k_\beta$, and its penalty function is $\mathcal M_k$, which has a unique minimizer over $U_k$ by Theorem~\ref{thm:convexity}(a).

\begin{theorem}[Convergence of the inner loop]\label{thm:inner}
Let Assumptions~\ref{ass:constraints}--\ref{ass:ref} and~\ref{ass:iter} hold, let $\hat\rho>\rho_\Theta$, and let $\bar\theta$ be the minimizer of $\mathcal M_k$ over $U_k$.
Run the inner loop of Algorithm~\ref{alg:mm} with $\eta=1/L_\Theta$ and $0<s\le1/(8L_\Theta\kappa_\Theta^2)$, where $L_\Theta$ is the smoothness constant~\eqref{eq:innerconst} of the step, and $\kappa_\Theta=L_\Theta/(\hat\rho-\rho_\Theta)$ is its condition number.
\begin{enumerate}
\item[(a)] There is a constant $Q$ such that $\|\theta^{k,t}-\bar\theta\|_2^2\le Q/t$ for every $t\ge1$.
\item[(b)] If the step~\eqref{eq:step} has a KKT point with multipliers in $\mathcal K$, then $\bar\theta$ is its unique solution, and for every $t\ge1$, the iterate $\theta^{k,t}$ violates each constraint of~\eqref{eq:step} by at most $\chi_0\max\{M_h,M_g\}\sqrt{Q/t}$.
\end{enumerate}
\end{theorem}

The theorem does not require $h$ or $g$ to be convex.
The proof tracks two errors, the distance of the parameters from the best ones for the current multipliers, and the distance of the multipliers from optimality, and shows that a weighted sum of the two decreases when the multipliers move slowly enough.
The inner loop is a two-time-scale gradient descent--ascent method~\cite{lin2020gradient} with constant step sizes, where the parameters enter strongly convexly and take the step $1/L_\Theta$, while the multipliers enter linearly and take a step smaller by a factor of at least $8\kappa_\Theta^2$.

In practice, the inner loop is stopped after finitely many iterations, and Lemma~\ref{lem:inexact} shows that the descent, the sign, and the rate of Theorem~\ref{thm:outer}, at the exact step points, survive when the errors in $\mathcal M_k$ are summable, which takes $O(\epsilon^{-6})$ inner iterations in total to reach $\epsilon$-stationarity.
We also tune $\hat\rho$, $\eta$, and $s$, since the constants in Theorems~\ref{thm:outer} and~\ref{thm:inner} are worst-case bounds.
The theorems still guide the tuning, with a larger $\hat\rho$ when the constraints are more nonconvex or the family is more nonlinear, and with $s$ much smaller than $\eta$.

\section{Convexity and global optimality}\label{sec:global}

Theorem~\ref{thm:outer} finds stationary points, and in general nothing better can be expected, since~\eqref{eq:ct} is nonconvex in the parameters.
Specifically, the volume term of the entropy is nonconvex in the map, the constraint functions are only weakly convex, and a nonlinear family of mappings is nonconvex in its parameters.
With the following convexity assumptions, however, we can find a global solution.

\begin{assumption}[Convex case]\label{ass:convex}
The family is linear in the parameters, $T_\theta=\sum_{i=1}^{n_\theta}\theta_i\Psi_i$ for fixed maps $\Psi_i$, so that Assumption~\ref{ass:param} holds with $\chi_2=\chi_3=0$.
The functions $h$ and $g$ are convex, or the functions $h_j$ and $g_j$ when they replace them.
There is $\mu_0>0$ such that $\sym DT_\theta(x)\succeq\mu_0I$ for every $\theta\in\Theta$ and every $x\in\X$.
\end{assumption}

The first condition holds for the random features of Example~\ref{ex:rf}, and for a network whose hidden layers are frozen and whose last layer is trained.
The second excludes a nonconvex target or hard-constraint set, unless each cell is assigned a convex part of it in advance through the functions $h_j$ and $g_j$ of \Sec\ref{sec:entropyimage}.
The third makes each piece strongly monotone on every open convex subset of its cell.
For a linear family, it is a linear matrix inequality in $\theta$ at each point $x$, so it can be added to the constraints that define $\Theta$, which stays convex and compact.
It also gives $\|DT_\theta(x)^{-1}\|_2\le1/\mu_0$, so Assumption~\ref{ass:iter} holds with $\Gamma=1/\mu_0$ for every choice of iterates.

The volume term is then the only nonconvex term left, and we remove it by anchoring the majorizer at the identity map.
Since $D\,\mathrm{id}=I$, the majorizer of Proposition~\ref{prop:mm} with $\hat T=\mathrm{id}$ is
\[
\mathcal S_{\mathrm{id}}(T)=\Expect\log p(X)-\Expect\log\det\sym DT(X)+\Expect V(T(X)),
\]
and the Ostrowski--Taussky inequality~\cite{ostrowski1951} gives $\mathcal S\le\mathcal S_{\mathrm{id}}$ on every map with $\sym DT\succ0$ almost everywhere, with equality when $DT$ is symmetric almost everywhere, in particular when each piece is the gradient of a convex function.
The gap between the two is the rotation in $DT$, which the symmetric part ignores.
Replacing $\mathcal E$ in~\eqref{eq:ct} by $\mathcal S_{\mathrm{id}}$ gives the problem
\begin{equation*}\label{eq:ctcvx}\tag{CT-c}
	\begin{array}{ll}
		\text{minimize} & \Expect\|T_\theta(X)-X\|_2^2+\xi\,\mathcal S_{\mathrm{id}}(T_\theta)\\
		\text{subject to} & \Expect h(T_\theta(X))\le-\epsilon_h,\\
		& g(T_{\theta,j}(z))\le-\epsilon_g\quad\text{for every $j$ and every $z\in Z_j$},\\
		& \theta\in\Theta,
	\end{array}
\end{equation*}
whose penalty form is $\Phi_{\mathrm{id}}(\theta)=F(T_\theta)+\xi\mathcal S_{\mathrm{id}}(T_\theta)$ on $\Theta$ and $+\infty$ otherwise.
Under Assumption~\ref{ass:convex}, problem~\eqref{eq:ctcvx} is a convex program, since $T_\theta$ is linear in $\theta$, the functions $h$, $g$, and $V$ are convex, and $-\log\det$ is convex on positive definite matrices.
The penalty $\Phi_{\mathrm{id}}$ is then convex and continuous on $\Theta$.
Algorithm~\ref{alg:mm} applies to it with $\mathcal S_{\mathrm{id}}$ in place of $\mathcal S_{T^k}$ in $f^k_\beta$ and $\mathcal M_k$, and with $U_k=\Theta$, since the majorizer is finite on all of $\Theta$ and no trust region is needed.
The outer loop is then the proximal point method on $\Phi_{\mathrm{id}}$, and the inner loop solves each proximal step.

\begin{theorem}[Global optimality]\label{thm:global}
Let Assumptions~\ref{ass:constraints}, \ref{ass:ref}, and~\ref{ass:convex} hold, let $\hat\rho>0$, and suppose that some $\theta\in\Theta$ satisfies the chance and hard constraints of~\eqref{eq:ctcvx} strictly.
If $\Lambda$ and $A$ are large enough and each step is solved exactly, then $\theta^k$ converges to a global solution $\theta^\star$ of~\eqref{eq:ctcvx}, and for every $k\ge1$,
\[
\Phi_{\mathrm{id}}(\theta^k)-\Phi_{\mathrm{id}}(\theta^\star)\le\frac{\hat\rho\,\|\theta^0-\theta^\star\|_2^2}{4k}.
\]
\end{theorem}

Strict feasibility ensures that the penalty form $\Phi_{\mathrm{id}}$ has the same solutions as~\eqref{eq:ctcvx} once $\Lambda$ and $A$ are large enough, and these solutions are global for the fixed cells and the fixed functions $h_j$ and $g_j$.
Compared with Theorem~\ref{thm:outer}, the proximal parameter only needs to be positive, since there is no negative curvature for it to dominate, and the rate concerns the objective and not a stationarity measure.
The inner loop approaches the solution of each step at the rate $O(1/t)$, as in Theorem~\ref{thm:inner}, with constants given in the proof.
The proximal parameter now balances the two loops, as a larger $\hat\rho$ improves the conditioning of the inner loop and slows the outer one.

The cost of this convexity is that $\mathcal S_{\mathrm{id}}$ is only an upper bound on $\mathcal S$.
Since the two problems share their constraints, the solution of~\eqref{eq:ctcvx} is feasible for~\eqref{eq:ct} with $\mathcal S$ in place of $\mathcal E$, and its objective there exceeds that of any feasible map $T_\theta$ in the family by at most $\xi(\mathcal S_{\mathrm{id}}(T_\theta)-\mathcal S(T_\theta))$.
This gap vanishes when $DT_\theta$ is symmetric almost everywhere, so the solution is at least as good as every feasible map in the family that has a symmetric derivative.
The two problems coincide when every map is of this kind, such as with pieces of the form $T_{\theta,j}=\nabla\varphi_{\theta,j}$, with potentials $\varphi_{\theta,j}=\sum_i\theta_i\varphi_{ji}$ linear in the parameters.
The random features of Example~\ref{ex:rf} with symmetric $B_j$ and $u_{jk}=w_{jk}a_k$ are of this form, with $\varphi_{\theta,j}(x)=\frac12x^TB_jx+v_j^Tx+\sum_kw_{jk}\log(1+e^{a_k^Tx-c_k})$.
The third condition of Assumption~\ref{ass:convex} then reads $\nabla^2\varphi_{\theta,j}\succeq\mu_0I$, which makes each potential strongly convex, and each piece a Brenier map.
If in addition $\X$ is convex and there is a single cell, the map is injective by strong monotonicity, so $\mathcal E=\mathcal S=\mathcal S_{\mathrm{id}}$ by Proposition~\ref{prop:ent}, and the algorithm minimizes the entropy of~\eqref{eq:ct} exactly and globally.

\section{Using strongly monotone maps}\label{sec:inj}

The results above hold for a general $P$, but in practice the algorithm sees $P$ only through samples, so they hold only at the samples.
In particular, Assumption~\ref{ass:iter} holds at the samples with a constant set by $\Phi(\theta^0)$, but is not enforced elsewhere.
The entropy term keeps the map from compressing mass at the samples, but the map can still fold between them, so that the images of nearby lines cross.
Since we replaced the entropy $\mathcal E$ by its lower bound $\mathcal S$, the part of it that can be estimated through samples, we have also lost the ability to account for overlap.
All these gaps, however, can be closed by a strongly monotone map.

We say that a map $T$ is \emph{strongly monotone} on a set $K$, with modulus $\mu_0>0$, if $(T(x)-T(x'))^T(x-x')\ge\mu_0\|x-x'\|_2^2$ for all $x,x'\in K$.
Brenier maps have this property when their potential is strongly convex~\cite{manole2024plugin}, but a strongly monotone map need not be a gradient.
We formalize below the benefits of this property.

\begin{theorem}[Benefits of strong monotonicity]\label{thm:mono}
Let Assumptions~\ref{ass:data} and~\ref{ass:ref} hold, and let $T$ be piecewise Lipschitz.
Suppose that each piece $T_j$ is strongly monotone with modulus $\mu_0$ on an open set that contains $C_j$.
\begin{enumerate}
\item[(a)] The map does not fold or collapse, with $\det DT\ge\mu_0^d$ and $\|DT^{-1}\|_2\le1/\mu_0$ almost everywhere on $\X$.
The straight paths $t\mapsto(1-t)x+tT(x)$ from different points $x$ of the same cell do not meet at any time $t\in[0,1]$.
\item[(b)] If the images $T(C_1),\ldots,T(C_J)$ are also pairwise disjoint, then the map does not overlap, that is, it is injective on $\X$, and therefore $\mathcal E(T)=\mathcal S(T)$.
\item[(c)] Let Assumptions~\ref{ass:constraints} and~\ref{ass:param} also hold, and suppose that every $T_\theta$ with $\theta\in\Theta$ has strongly monotone pieces as above, with the same $\mu_0$.
Then Assumption~\ref{ass:iter} holds with $\Gamma=1/\mu_0$, at the samples and everywhere else on $\X$.
If the images of the cells are also pairwise disjoint for every $\theta\in\Theta$, then the KKT points in Theorem~\ref{thm:outer}(c) are KKT points of~\eqref{eq:ct} with the entropy $\mathcal E$.
\end{enumerate}
\end{theorem}

A map folds where $\det DT$ changes sign, which the lower bound in part~(a) rules out on all of $\X$.
Part~(b) rules out overlap, with the disjoint images also ruling out overlap between pieces.
Part~(c) describes the algorithm when the conditions are built into the family.
The algorithm then works with the entropy instead of its lower bound, and the constant $\Gamma$ no longer depends on the samples or on $\Phi(\theta^0)$.

We can obtain strong monotonicity through a bound on the derivative.
If a continuously differentiable map $T$ satisfies $\sym DT\succeq\mu_0I$ on an open convex set, then integrating $DT$ along the segment between any two points $x$ and $x'$ of the set gives $(T(x)-T(x'))^T(x-x')\ge\mu_0\|x-x'\|_2^2$, so $T$ is strongly monotone there with modulus $\mu_0$.
The bound on $\sym DT$ is a pointwise condition, so we can check it on a finite grid with a margin that covers the points in between.
Disjointness of the images is not pointwise, but it becomes so when we fix disjoint regions $Y_1,\ldots,Y_J$ in advance and require each cell to land in its own region.

\begin{lemma}[Check on a grid]\label{lem:inj}
Let $T$ be piecewise $b$-Lipschitz, and let $Y_1,\ldots,Y_J$ be pairwise disjoint.
For each $j$, let $K_j\supseteq C_j$ be an open convex set on which $DT_j$ is $L_D$-Lipschitz, and let $\tilde Z_j\subset K_j$ be a finite grid such that every point of $K_j$ is within distance $r$ of a grid point.
Suppose that for every $j$,
\begin{enumerate}
\item[(i)] $\sym DT_j(z)\succeq(\mu_0+L_Dr)I$ for every $z\in\tilde Z_j$, and
\item[(ii)] the closed ball of radius $br$ about $T_j(z)$ lies in $Y_j$ for every $z\in\tilde Z_j$ within distance $r$ of $C_j$.
\end{enumerate}
Then each piece $T_j$ is strongly monotone on $K_j$ with modulus $\mu_0$, and the images $T(C_1),\ldots,T(C_J)$ are pairwise disjoint, so Theorem~\ref{thm:mono}(a) and~(b) apply to $T$.
\end{lemma}

The margins $L_Dr$ and $br$ bound how much the derivative and the map can change within distance $r$ of a grid point.
These conditions can be checked on the map that the algorithm returns, or imposed on the parameters.
For random features and closed convex regions $Y_j$, they are convex in the parameters when $L_D$ and $b$ are replaced by their bounds in terms of the weights, so they can be added to the constraints that define $\Theta$, and Theorem~\ref{thm:mono}(c) then applies.
For neural networks, they are nonconvex in the parameters, so we check them on the final map instead.

\section{Out-of-sample feasibility}\label{sec:oos}

As noted in the previous section, problem~\eqref{eq:ct} imposes its constraints under $P$, but in practice the algorithm sees $P$ only through samples.
In this section, we compute the map from the samples $X_1,\ldots,X_n$, and show how to satisfy the constraints of problem~\eqref{eq:exact} at points not seen in training.
We use the Lipschitz bound to transfer the hard constraint from finitely many points to all of $\I$, and use the bounded complexity of the family to likewise transfer the chance constraint.

To obtain out-of-sample feasibility, we assume that the map satisfies the hard constraint with margins on finite grids, one for each cell, and the chance constraint with a margin on the samples.
For each cell, let $Z_j$ be a finite set that covers $\I\cap C_j$ within $r$, that is, every point of $\I\cap C_j$ is within distance $r$ of a point of $Z_j$.
The points of $Z_j$ need not lie in $C_j$, because the piece $T_j$ is defined everywhere, so $Z_j$ may consist of the points of a grid that lie within $r$ of $\I\cap C_j$.
The chance constraint, in contrast, can only be imposed at the samples, through their empirical distribution $P_n$.
Since the map is computed from the same samples, it can satisfy the constraint under $P_n$ and still violate it under $P$, and this is more likely when the family is large.
We therefore impose the constraint with a margin $\epsilon_n$ that grows with the number of parameters $n_\theta$ and shrinks with the number of samples $n$.
The following theorem shows that, with both margins, the constraints hold at every point of $\I$ and under $P$.

\begin{theorem}[Out-of-sample feasibility]\label{thm:oos}
Let Assumptions~\ref{ass:data}, \ref{ass:constraints}, and~\ref{ass:param} hold with cells that do not depend on the samples, let $\Theta$ lie in a ball of radius $D_\Theta$, and let $|h(T_\theta(x))|\le h_{\max}$ for all $\theta\in\Theta$ and $x\in\X$.
Let each $Z_j$ cover $\I\cap C_j$ within $r$, let $\gamma\in(0,1)$, and let
\[
\epsilon_n=\frac{2M_h\chi_0D_\Theta+h_{\max}\sqrt{n_\theta\log(9n)}+h_{\max}\sqrt{2\log(1/\gamma)}}{\sqrt n}.
\]
Consider the conditions
\begin{enumerate}
\item[(i)] $g(T_{\theta,j}(z))\le-bM_gr$ for every $j$ and every $z\in Z_j$, and
\item[(ii)] $\Expect_{P_n}h(T_\theta(X))\le-\epsilon_n$.
\end{enumerate}
Then (a) every $\theta\in\Theta$ that satisfies condition~(i) has $g(T_\theta(x))\le0$ for every $x\in\I$, and (b) with probability at least $1-\gamma$, every $\theta\in\Theta$ that satisfies condition~(ii) has $\Expect h(T_\theta(X))\le0$, and hence $\Prob\{T_\theta(X)\notin\Omega\}\le\delta$.
\end{theorem}

We call $bM_gr$ the \emph{hard margin} and $\epsilon_n$ the \emph{chance margin}.
With these margins as $\epsilon_g$ and $\epsilon_h$, conditions~(i) and~(ii) are the constraints of~\eqref{eq:ct} with $P_n$ in place of $P$.

Part~(a) involves no probability.
Every point of $\I$ is within $r$ of a grid point, so its image is within $br$ of the image of that grid point, and $g$ changes by at most $M_gbr$ in between, as in discretization methods for semi-infinite programs~\cite{hettich1993semi}.
Since we choose the grid, we can make $r$, and with it the hard margin, as small as our computation allows.
Part~(a) also holds when condition~(i) uses the functions $g_j$ of \Sec\ref{sec:entropyimage} on each cell, since $\{g_j\le0\}\subseteq\{g\le0\}$.

Part~(b) holds with high probability over the samples, since the average of $h$ over $P$ then exceeds its average over $P_n$ by at most the chance margin for every map in the family.
The first two terms in the definition of $\epsilon_n$ account for choosing the map from the samples, and the last accounts for the probability $\gamma$.
For a fixed $\gamma$, the second term dominates as $n$ grows, so the chance margin shrinks at the rate $\epsilon_n=O(\sqrt{n_\theta\log n/n})$.
Part~(b) also holds when condition~(ii) uses the functions $h_j$ on each cell, since they imply the chance constraint as well.

When the family has many parameters, such as the networks of Example~\ref{ex:mlp}, a holdout set gives instead a margin that needs no complexity bound.
Specifically, if $X'_1,\ldots,X'_m$ are samples of $P$ that are independent of each other and of the samples that determine $T$, then Hoeffding's inequality gives, with probability at least $1-\gamma$,
\begin{equation}\label{eq:holdout}
\Expect h(T(X))\le\frac1m\sum_{l=1}^mh(T(X'_l))+h_{\max}\sqrt{\frac{2\log(1/\gamma)}m}.
\end{equation}
Unlike the chance margin, however, this bound cannot be imposed during training, since adjusting the map to the holdout samples breaks their independence.

\begin{remark}[High dimensions]\label{rem:highdim}
The grids of Theorem~\ref{thm:oos} and Lemma~\ref{lem:inj} are practical only in low dimensions, since their size grows exponentially with the dimension.
In high dimensions, we can instead impose the hard constraint at points sampled from $\I$, add points where the current map violates it most as training proceeds, and check the final map at new points.

If the final map satisfies the hard constraint at $m$ new points drawn independently from a distribution on $\I$, then with confidence $1-\gamma$ it violates the constraint with probability at most $\log(1/\gamma)/m$ under that distribution, since a map that violates it with probability $p$ passes all $m$ checks with probability at most $e^{-pm}$.
The chance constraint can be checked at new samples of $P$ through~\eqref{eq:holdout}.
Neither check depends on the dimension, but the hard constraint is then guaranteed only with high probability and not at every point of $\I$.
\end{remark}

So far, we have shown that the margins make the computed map feasible under $P$, but not how its objective compares with the best possible one.
In the convex case of \Sec\ref{sec:global}, where the algorithm finds a global solution of the problem at the samples, the following theorem shows that the computed map is also nearly optimal under $P$.

\begin{theorem}[Near optimality under $P$]\label{thm:nearopt}
Let Assumptions~\ref{ass:data}, \ref{ass:constraints}, \ref{ass:ref}, and~\ref{ass:convex} hold with cells that do not depend on the samples, and take the grids and margins of Theorem~\ref{thm:oos}, with $\epsilon_g=bM_gr$ and $\epsilon_h=\epsilon_n$.
Let $\hat\theta_n$ solve~\eqref{eq:ctcvx} with $P_n$ in place of $P$.
Let $\mathcal J$ be the objective of~\eqref{eq:ctcvx} under $P$, let $\mathcal J^\star$ be its optimal value under $P$ without the chance margin, that is, with $\epsilon_h=0$, and suppose that~\eqref{eq:ctcvx} is feasible under $P$ for some $\epsilon_h>0$.
Then there is a constant $C$ that does not depend on $n$ or $\gamma$ such that, for all $n$ large enough for the given $\gamma$, with probability at least $1-3\gamma$, the map $T_{\hat\theta_n}$ satisfies the constraints of~\eqref{eq:exact}, and
\[
\mathcal J(\hat\theta_n)\le\mathcal J^\star+C\sqrt{\frac{n_\theta\log n+\log(1/\gamma)}n}.
\]
\end{theorem}

The map computed from the samples is therefore feasible under $P$, and its objective is close to that of the best map in the family with the same hard margin, which we could only find if we knew $P$.
The loss comes from the chance margin, which tightens the constraint, and from averaging the objective over the samples, and it vanishes as $n$ grows.

\section{Choosing cells}\label{sec:cells}

Recall that our map consists of pieces $T_j$, one per cell $C_j$, such that it can effectively send samples to disjoint target regions.
Choosing the cells amounts to deciding which samples go to which region of the target, and where the boundaries run between them.
We first label each sample with a region of the target, and improve the labels as in $k$-means, alternately fitting map pieces to the labels and relabeling each sample by the piece that moves it least, with a penalty for landing outside $\Omega$.
We then place the boundaries by solving a classification problem with the final labels.

\subsection{Target regions}\label{sec:regions}

\begin{figure}[!t]
\centering
\begin{minipage}[t]{0.32\textwidth}
\centering
\includegraphics[width=\linewidth]{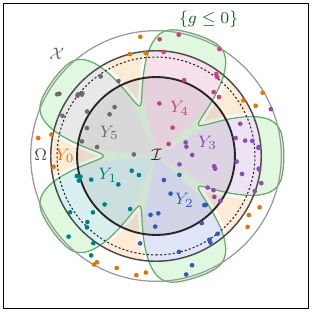}

\small (a) Target regions and labels.
\end{minipage}\hfill
\begin{minipage}[t]{0.32\textwidth}
\centering
\includegraphics[width=\linewidth]{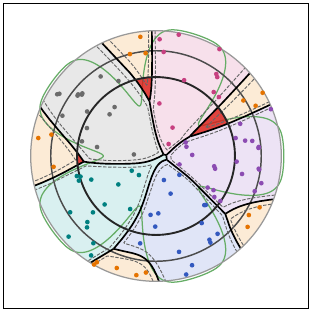}

\small (b) No cell margin.
\end{minipage}\hfill
\begin{minipage}[t]{0.32\textwidth}
\centering
\includegraphics[width=\linewidth]{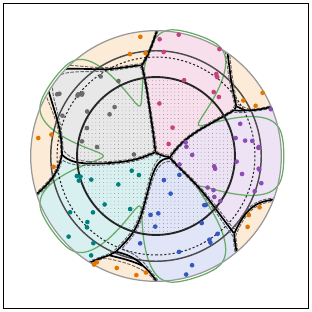}

\small (c) Cell margin on $Z$.
\end{minipage}
\caption{Choosing the cells for six pieces, with $P$ uniform on the unit disk $\X$ centered at the origin and $n=100$ samples.
The hard-constraint set is a flower with five petals (green), centered at the origin, and the target $\Omega$ is a disk with the same center that cuts every petal.
The designated set $\I$ (solid circle) is a smaller disk, and the designated samples lie within $\bar r=5r$ of $\I$ (dashed circle).
(a)~The parts of $\Omega$ in a convex sector of each petal are the allowed regions $Y_1,\ldots,Y_5$, and the notches of $\Omega$ between the petals form the forbidden region $Y_0$.
Each sample is labeled by a target region and colored by its label.
(b)~The cells of~\eqref{eq:classify} without the cell margin, with scores from a network with two hidden layers of $32$ $\tanh$ units.
The boundaries (solid) lie as far from the samples as the weight bounds allow, with the gap $t$ marked by the dashed curves, where the two largest scores differ by $t$, but part of $\I$ (red) falls in the cell of $Y_0$.
(c)~With the cell margin on the grid $Z$ (gray dots), $\I$ lies in the cells of $Y_1,\ldots,Y_5$, and the map tears inside $\I$ between them.}
\label{fig:cells}
\end{figure}

We assign to each piece a region of the target, its \emph{target region}.
Every piece should send its samples into $\Omega$, and a piece that acts on $\I$ must also send them into the hard-constraint set $\{g\le0\}$.
We therefore take as target regions finitely many disjoint compact parts of $\Omega$, each of which lies either in a convex part of $\{g\le0\}$ or outside $\{g\le0\}$.
A piece is \emph{allowed} on $\I$ if its target region lies in $\{g\le0\}$, and \emph{forbidden} otherwise.
In Figure~\ref{fig:cells}(a), for example, $\{g\le0\}$ is a flower with five petals, and $\Omega$ is a disk with the same center that cuts every petal.
The parts of $\Omega$ in a convex sector of each petal are the allowed regions $Y_1,\ldots,Y_5$, and the notches of $\Omega$ between the petals form the forbidden region $Y_0$.

We constrain each piece to map into its target region through the functions $h_j$ and $g_j$ of \Sec\ref{sec:entropyimage}.
For an allowed piece, $\{g_j\le0\}$ is a convex part of $\{g\le0\}$ that contains its target region, so $h_j$ and $g_j$ can be convex even when $\Omega$ and $\{g\le0\}$ are not.
An allowed region may also be a bounded part of $\{g\le0\}$ outside $\Omega$, for instance when it is closer to $\I$, and the chance constraint then limits how many samples go there.

\subsection{Labeling samples}\label{sec:labels}

With the regions fixed, we assign each sample $X_i$ to one of the pieces, and call the index $\ell_i$ of that piece the label.
We call the samples within distance $\bar r$ of $\I$ \emph{designated} and the others \emph{free}, and a designated sample may only be labeled by an allowed piece, so that the pieces that act near $\I$ satisfy the hard constraint.
The band of width $\bar r$ around $\I$ is needed to place the boundaries, and \Sec\ref{sec:boundaries} shows how wide it must be.
Figure~\ref{fig:cells}(a) shows such labels for the six pieces of the example above.

To obtain initial labels, we compute a smooth map by Algorithm~\ref{alg:mm} with a single cell and $\xi=0$.
A single cell cannot tear, so this map may be infeasible, but it shows where the mass wants to go.
We then label each sample by the piece whose target region is nearest to its image, among the allowed pieces for a designated sample.

The initial labels may not be good, so we fit a preliminary map to them, which tests the labels, suggests better ones, and gives a starting map for Algorithm~\ref{alg:mm}.
Let $Z$ be a finite grid that covers $\I$ within $r$.
Given the labels, we solve
\begin{equation}\label{eq:cells}
\begin{array}{ll}
\text{minimize} & \displaystyle\frac1n\sum_{i=1}^n\bigl\|T_{\ell_i}(X_i)-X_i\bigr\|_2^2\\[2.5ex]
\text{subject to} & \displaystyle\frac1n\sum_{i=1}^nh\bigl(T_{\ell_i}(X_i)\bigr)\le-\epsilon_n,\\[2.5ex]
& g_j(T_j(z))\le-bM_gr\quad\text{for every $z\in Z$ and every allowed $j$},\\[0.5ex]
& \sym DT_{\ell_i}(X_i)\succeq\mu_0I\quad\text{for every $i$},\\[0.5ex]
& \theta\in\Theta,
\end{array}
\end{equation}
which is problem~\eqref{eq:ct} with $\xi=0$ and the margins of Theorem~\ref{thm:oos}, with each sample assigned to the piece of its label.
It has no entropy term, since this is only a preliminary map, but the constraint on $\sym DT_{\ell_i}$ keeps the derivative invertible at the samples, so that its solution can start Algorithm~\ref{alg:mm} with $\xi>0$.
Since we have not chosen the cells yet, we do not know which allowed piece will act on which part of $\I$, so every allowed piece is constrained to map all of $Z$ into its part of $\{g\le0\}$.
For random features with convex $h_j$ and $g_j$, it is a conic program.
For networks, the constraint on $\sym DT_{\ell_i}$ is not convex in the weights, so we drop it and solve the problem like~\eqref{eq:ct} by Algorithm~\ref{alg:mm} with a small $\xi>0$, whose volume term keeps the derivative invertible at the samples instead.

Each solve of~\eqref{eq:cells} then suggests better labels.
It returns the pieces and the chance multiplier $\lambda$, and we relabel each sample by the \emph{cost rule}, which picks the piece that minimizes the displacement of the sample plus $\lambda$ times its surrogate value, among the allowed pieces for a designated sample.
Every allowed piece satisfies the hard constraint on all of $Z$, so a designated sample may switch between allowed pieces without violating it.
The multiplier also settles the choice for a designated sample between an allowed region outside $\Omega$, which is close but misses the target, and a farther one inside $\Omega$.
We keep the new labels only if~\eqref{eq:cells} stays feasible with a smaller displacement, and we stop when the labels no longer change or the new ones are not kept.
With exact solves, this happens after finitely many iterations, since each accepted labeling strictly decreases the displacement, and there are finitely many labelings.
The final labels need not be optimal, however, so the labeling is a heuristic.

\subsection{Placing boundaries}\label{sec:boundaries}

The labels assign only the samples to pieces, while the cells must cover all of $\X$, so we still need to decide where the boundaries between the cells run.
We place these boundaries by fitting one score function per piece to the labels, so that each sample falls in the cell of its label.
The score $s_j(x)$ measures how strongly the point $x$ belongs to piece $j$, and $x$ is assigned to the cell of the piece with the highest score.
Let $s(x)=(s_1(x),\ldots,s_J(x))$ be a network as in Example~\ref{ex:mlp}, with one output per piece, weights $W_l$, and biases $v_l$, and let
\begin{equation}\label{eq:score}
C_j=\bigl\{x\in\X\bigm|s_j(x)\ge s_i(x)\text{ for all }i\bigr\},
\end{equation}
with ties assigned to the smallest index.
The boundary between $C_i$ and $C_j$ lies where $s_i$ and $s_j$ tie for the highest score, so the gap $s_j(x)-s_i(x)$ indicates how far $x$ lies from it.
The bounds $\|W_l\|_2\le\bar w_l$ of the example give $\|Ds(x)\|_2\le c_\sigma^{n_\ell-1}\bar w_1\cdots\bar w_{n_\ell}$, and since $\|e_j-e_i\|_2=\sqrt2$,
\[
\|\nabla s_j(x)-\nabla s_i(x)\|_2\le L_s,
\qquad
L_s=\sqrt2\,c_\sigma^{n_\ell-1}\bar w_1\cdots\bar w_{n_\ell},
\]
for all $i$, $j$, and $x$.
The gap therefore changes by at most $L_s$ per unit of distance, so a point where $s_j$ exceeds every other score by $t$ lies at distance at least $t/L_s$ from the boundary of $C_j$.
Given the labels, the \emph{cell constraints}
\begin{equation}\label{eq:cellcons}
s_{\ell_i}(X_i)\ge s_j(X_i)+t\quad\text{for all $i$ and all $j\ne\ell_i$},
\end{equation}
with $t>0$, which rules out ties on the boundaries, put each sample in the cell of its label with a gap of at least $t$, so every point within $t/L_s$ of a sample also lies in the cell of its label.

Points of $\I$ farther than $t/L_s$ from every designated sample are not covered, however.
A boundary may cross $\I$ there and put part of $\I$ in the cell of a forbidden piece, which sends it outside the hard-constraint set, as Figure~\ref{fig:cells}(b) shows.
As in \Sec\ref{sec:oos}, we rule this out with a margin on the grid $Z$ that covers $\I$.

\begin{lemma}[Cell margin]\label{lem:cellmargin}
Let the scores satisfy $\|\nabla s_j(x)-\nabla s_i(x)\|_2\le L_s$ for all $i$, $j$, and $x$, let $Z$ be a finite set that covers $\I$ within $r$, and suppose that for every $z\in Z$ some allowed piece $j$ satisfies $s_j(z)>s_i(z)+L_sr$ for every forbidden piece $i$.
Then $\I$ lies in the allowed cells.
\end{lemma}

We call $L_sr$ the \emph{cell margin}, and at each grid point $z$ we require an allowed piece $j(z)$, for instance the label of the designated sample nearest to $z$, to beat every forbidden piece by this margin.
The margin separates the allowed pieces only from the forbidden ones, so the boundaries between allowed pieces may still cross $\I$, and the map may tear there, as it does in Figure~\ref{fig:cells} between the cells of $Y_1,\ldots,Y_5$.

Given the labels and the margin, the scores with the largest gap $t$ solve
\begin{equation}\label{eq:classify}
\begin{array}{ll}
\text{maximize} & t\\[0.5ex]
\text{subject to} & s_{\ell_i}(X_i)\ge s_j(X_i)+t\quad\text{for every $i$ and every $j\ne\ell_i$},\\[0.5ex]
& s_{j(z)}(z)\ge s_i(z)+L_sr+t\quad\text{for every $z\in Z$ and every forbidden $i$},\\[0.5ex]
& \|W_l\|_2\le\bar w_l,\ \|v_l\|_2\le\bar v_l\quad\text{for every $l$},
\end{array}
\end{equation}
where the variables are $t$ and the weights and biases of the network.
It is not convex in the weights, but a local solution suffices, since any weights that satisfy the constraints with $t>0$ satisfy Lemma~\ref{lem:cellmargin}.
Furthermore, with scores $s_j(x)=b_j^Tx+v_j+\sum_ku_{jk}\sigma(a_k^Tx-c_k)$ built from the random features of Example~\ref{ex:rf}, and the bounds $\|b_j-b_i\|_2+\frac14\sum_k\|a_k\|_2|u_{jk}-u_{ik}|\le L_s$ in place of the weight bounds, it is a second-order cone program.
Maximizing $t$ places each boundary as far from the samples as the weight bounds allow, which is the large-margin choice of a support vector machine.
Figure~\ref{fig:cells}(c) shows the resulting cells, which keep $\I$ out of the cell of $Y_0$.

The band of designated samples, which enters through the labels $\ell_i$, makes~\eqref{eq:classify} feasible, as the following lemma shows for scores that need only satisfy gradient bounds.

\begin{lemma}[Sufficient band width]\label{lem:band}
Let $Z$ lie within $r$ of $\I$, let the samples be distinct, let $0<\hat L_s\le L_s$, let $\bar r\ge(1+L_s/\hat L_s)r$, and let every designated sample have an allowed label.
Then, for every choice of allowed pieces $j(z)$ with $z\in Z$, some continuously differentiable scores with $\|\nabla s_j(x)-\nabla s_i(x)\|_2\le L_s$ for all $i$, $j$, and $x$, and $\|\nabla s_j(x)-\nabla s_i(x)\|_2\le\hat L_s$ for allowed $j$ and forbidden $i$, satisfy the cell constraints and the cell margin of~\eqref{eq:classify} for some $t>0$.
\end{lemma}

The band is needed because the cell margin gives the allowed piece $j(z)$ a lead of at least $L_sr$ at each grid point $z$, and this lead shrinks by at most $\hat L_s$ per unit of distance.
An allowed piece therefore wins within $L_sr/\hat L_s$ of $Z$, so no sample there may have a forbidden label.
Since the grid points lie within $r$ of $\I$, this holds when every sample within $(1+L_s/\hat L_s)r$ of $\I$ is designated, that is, when $\bar r\ge(1+L_s/\hat L_s)r$.
For the fitted scores, $\hat L_s$ is the largest of $\|\nabla s_j(x)-\nabla s_i(x)\|_2$ over allowed $j$, forbidden $i$, and all $x$, and in Figure~\ref{fig:cells}, $L_s\approx17$ and $\hat L_s\approx6.9$, so the band needs width about $3.5r$, and we use $\bar r=5r$.
Since $\hat L_s$ depends on the fitted scores, in practice we choose the band with some slack and widen it if~\eqref{eq:classify} has no solution with $t>0$.

\subsection{Overall procedure}\label{sec:cellprocedure}

Algorithm~\ref{alg:cells} combines these steps.
In addition to the conditions of \Sec\ref{sec:labels}, it keeps new labels only if~\eqref{eq:classify} still has a solution with $t>0$, so that we can place the boundaries for the final labels.
Once the loop stops, the cells are those of the scores from~\eqref{eq:classify}, solved with the final labels.
A cell that contains no sample, such as a sliver near the boundary of $\X$, is constrained only at the grid points, so it is merged into an adjacent cell, an allowed one if it meets $\I$ and one exists, and the sets $Z_j$ are recomputed for the merged cells.

\begin{algorithm}
\caption{Choosing the cells.}
\label{alg:cells}
\begin{algorithmic}[1]
\Require target regions and allowed pieces with their functions $g_j$, grid $Z$, band width $\bar r$, margins $bM_gr$, $\epsilon_n$, and $L_sr$.
\State Run Algorithm~\ref{alg:mm} with a single cell and $\xi=0$ to obtain a smooth map $T^{\mathrm s}$.
\State $\ell_i\gets$ the piece whose target region is nearest to $T^{\mathrm s}(X_i)$, among the allowed pieces if $X_i$ is designated.
\State \textbf{if}~\eqref{eq:cells} with $\ell$ is infeasible, or~\eqref{eq:classify} with $\ell$ has no solution with $t>0$, \textbf{stop} and revise the target regions.
\Loop
\State Solve~\eqref{eq:cells} with the labels $\ell$ to obtain the pieces $T_j$ and the chance multiplier $\lambda$.
\State $\ell'_i\gets\operatorname{argmin}_j\|T_j(X_i)-X_i\|_2^2+\lambda h(T_j(X_i))$ for each sample, over the allowed pieces $j$ if $X_i$ is designated.
\State \textbf{if} $\ell'=\ell$, or~\eqref{eq:cells} with $\ell'$ is infeasible or does not decrease the displacement, or~\eqref{eq:classify} with $\ell'$ has no solution with $t>0$, \textbf{stop}.
\State $\ell\gets\ell'$.
\EndLoop
\State Take the solutions of~\eqref{eq:classify} and~\eqref{eq:cells} for the last accepted labels $\ell$, let $C_j$ be the cells~\eqref{eq:score} of the scores, and merge every cell that contains no sample into an adjacent cell.
\end{algorithmic}
\end{algorithm}

On the final cells, each sample lies in the cell of its label, and $\I$ lies in the allowed cells.
The pieces from the final solve of~\eqref{eq:cells} are therefore a feasible starting point $\theta^0$ for Algorithm~\ref{alg:mm}, with $\Phi(\theta^0)<\infty$.
For Lemma~\ref{lem:inj}, the sets $K_j$ can be the open $r$-neighborhoods of the convex hulls of the cells, and the sets $Y_j$ can be disjoint closed sets that contain the target regions, since condition~(ii) of the lemma applies to whole cells, including the points that the chance constraint allows to miss $\Omega$.
Lastly, since the cells depend on the samples, the chance margin of Theorem~\ref{thm:oos} requires choosing them from an independent portion of the dataset.

\section{Numerical experiments}\label{sec:numerics}

We now apply our method to a series of tasks, in which $P$ is the output distribution of a pretrained generative model or a distribution that we sample directly.
For each task, we specify $P$, the constraints, the family of maps, and the entropy weight $\xi$.
We report the displacement and the constraint violation on held-out samples, and when the map is deployed, also the metric of the task.
Training and inference ran on a desktop with an AMD Ryzen 5 5600G CPU and one NVIDIA RTX A5000 GPU.
Network evaluations use the GPU.
When a task is executed in MuJoCo, the CPU steps the physics and the GPU handles rendering.

\subsection{Robotic manipulation}\label{sec:robotic-manipulation}

\begin{figure}[t]
\centering
\begin{subfigure}[t]{0.32\textwidth}
  \centering
  \includegraphics[width=\linewidth]{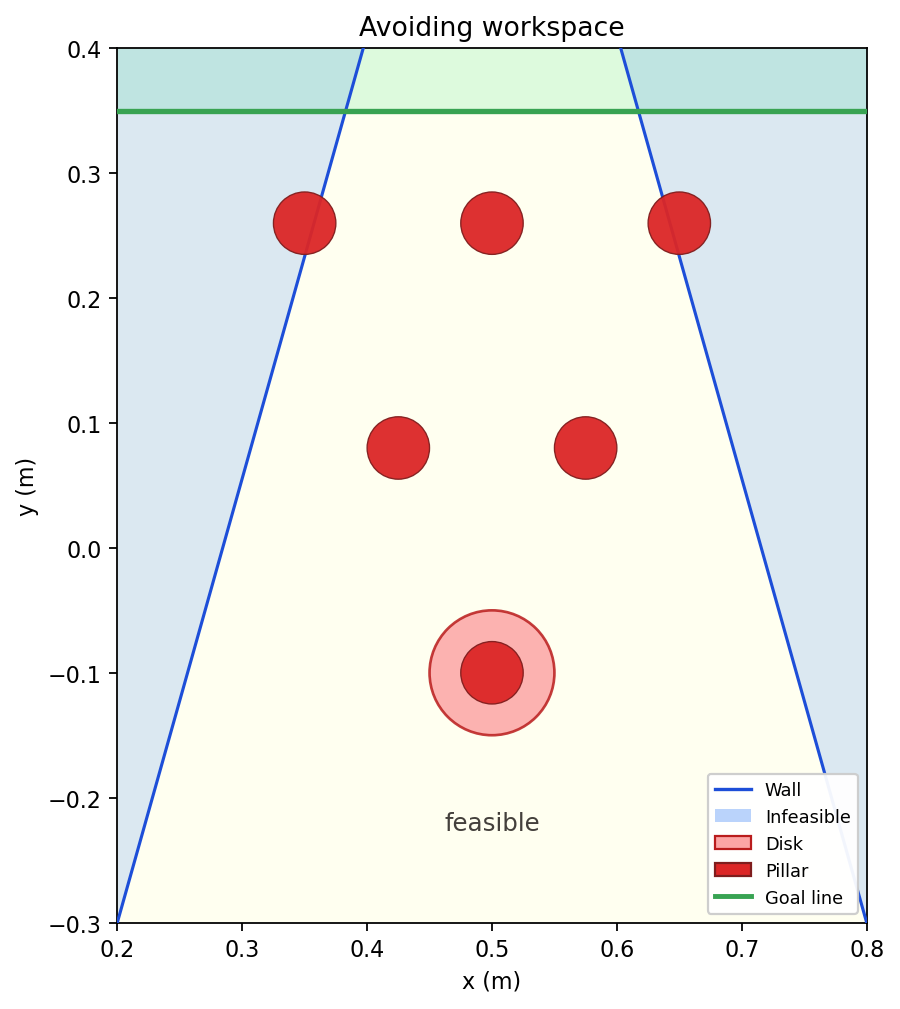}
  \caption{The workspace.}
  \label{fig:avoiding-workspace}
\end{subfigure}\hfill
\begin{subfigure}[t]{0.32\textwidth}
  \centering
  \includegraphics[width=\linewidth]{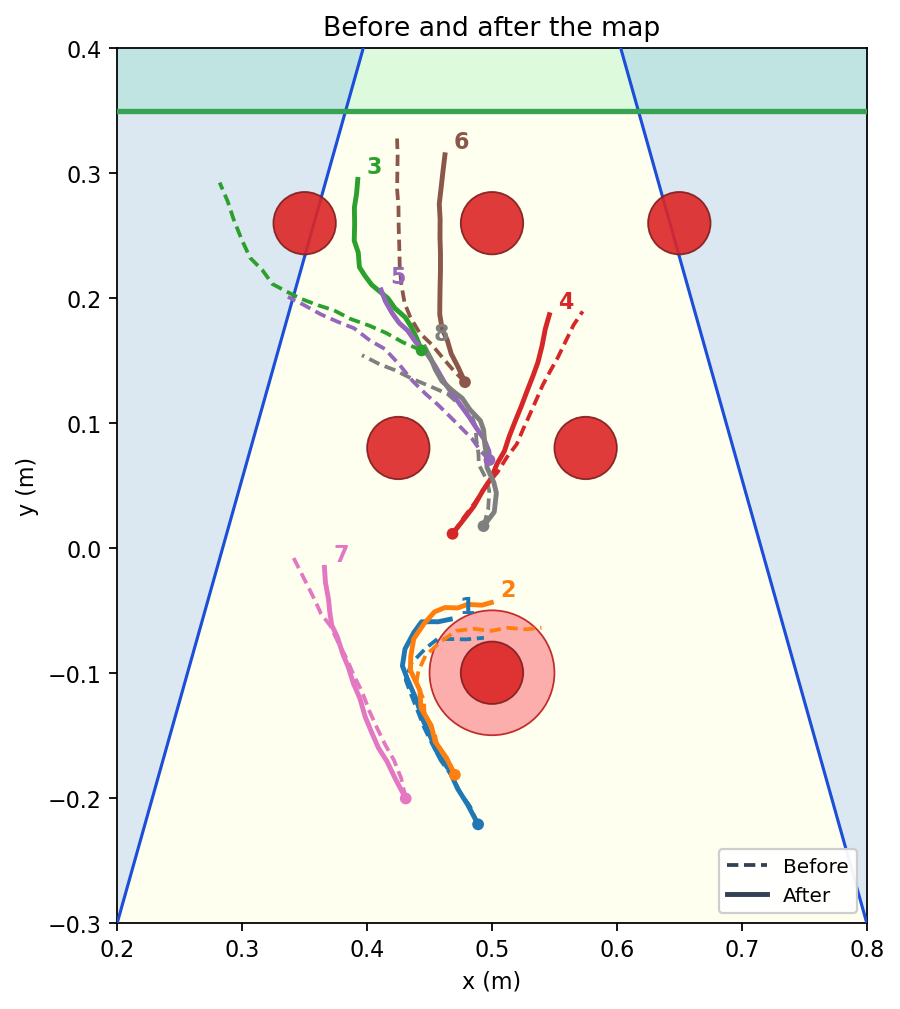}
  \caption{Plans before vs.\ after map.}
  \label{fig:avoiding-push}
\end{subfigure}\hfill
\begin{subfigure}[t]{0.32\textwidth}
  \centering
  \includegraphics[width=\linewidth]{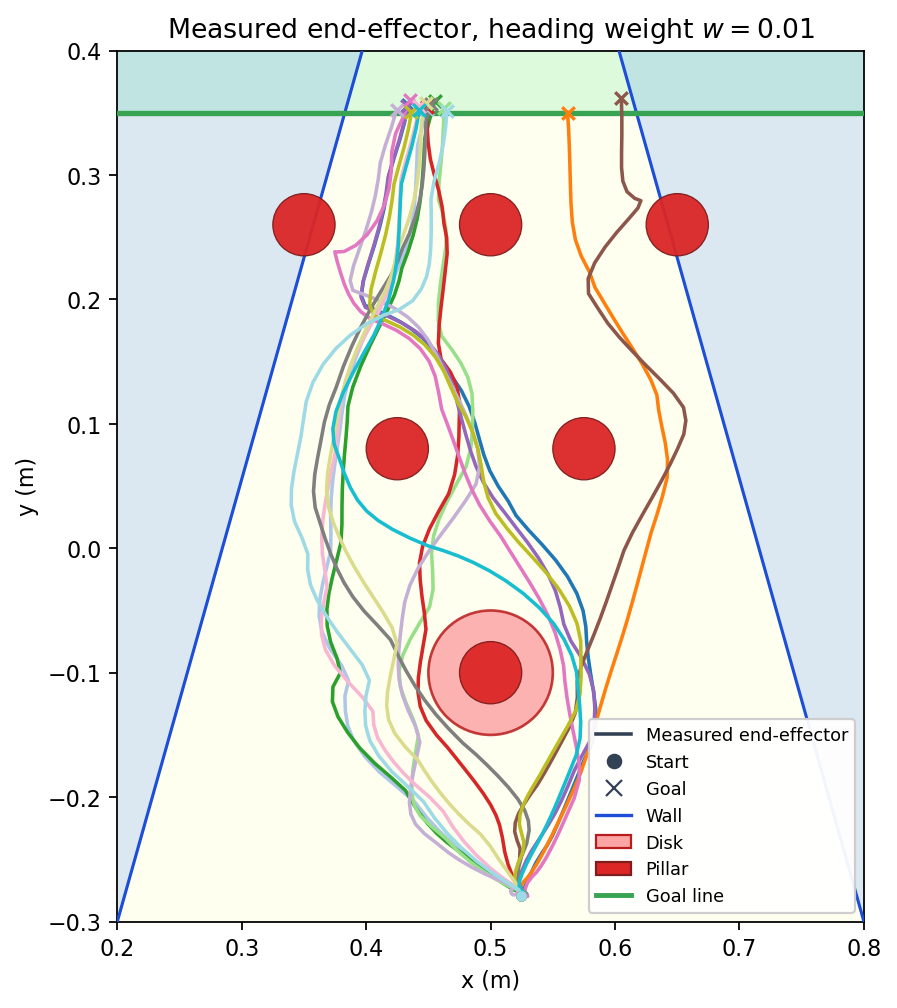}
  \caption{Executed paths.}
  \label{fig:avoiding-measured}
\end{subfigure}
\caption{The Avoiding task.
(a) The arm stays in the unshaded funnel, outside the disk and the pillars, and finishes on the goal line.
(b) Eight held-out plans. Each color is one plan, dashed before the map and solid after it.
(c) Measured path of the end-effector in $16$ episodes, with heading weight $w=0.01$.
Circles mark the start and crosses mark the goal.}
\label{fig:avoiding}
\end{figure}

In the Avoiding task of the D3IL benchmark, a robot arm must move from the bottom of a funnel to a goal line while staying inside the funnel and clear of a front disk and six staggered pillars, as shown in Figure~\ref{fig:avoiding-workspace}.
Imitation learning trains such a robot from expert demonstrations without a hand-crafted reward, and generative policies based on diffusion or flow matching have become standard, because they capture the multimodal trajectories that arise when humans solve a task in more than one way~\cite{xu2025can}.
In this task, the demonstrators pass the front disk on either side and thread different gaps between the pillars.
Even a well-trained policy can fail at deployment, however, since a poor random draw, or a state that drifts away from the demonstrations as errors accumulate, can produce a plan that clips an obstacle, leaves the funnel, or violates the dynamics of the arm.
Instead of retraining the policy or collecting failure data, we keep a pretrained flow-matching policy fixed, and correct each plan that it proposes with a transport map before the arm executes it, which keeps the corrected plans close to the demonstrated behavior.

Following Xu et al.~\cite{xu2025can}, the policy predicts a plan of $16$ steps instead of a single action.
A plan is a vector $x=(a_0,o_0,\ldots,a_{15},o_{15})\in\reals^d$ with $d=96$, where $a_t\in\reals^2$ is the commanded change in the desired position of the end-effector at time $t$, and the state $o_t=(e^{\mathrm{des}}_t,e_t)\in\reals^4$ holds its desired and measured positions.
Given the start $o_0$, the policy draws a plan by integrating its learned velocity field for $10$ Euler steps, with $o_0$ written into the first step.
The distribution $P$ is that of the plans that the policy generates from feasible starts $o_0$, which lie inside the funnel and outside the disk.
The map acts on plans with every channel scaled to $[-1,1]$, and the constraints are evaluated in meters.
We use a single cell and the map
\[
T_\theta(x)=x+f_\theta(x),
\]
where $f_\theta$ is a three-layer network of Example~\ref{ex:mlp} with the SiLU activation and width $512$.
Its last layer starts at zero, so $T_{\theta^0}$ is the identity, and the map keeps the start $o_0$ fixed.

Every plan must satisfy the constraints, so we measure the violation of the $i$th constraint by a function $h_i\ge0$, with $h_i(x)=0$ if and only if the plan $x$ satisfies it.
The constraint $\Expect h_i(T_\theta(X))\le0$ of~\eqref{eq:ct}, with no margin, then imposes it on almost every plan, and not only with probability $1-\delta$.
Each $h_i$ is a sum of squared hinges.
The funnel lies below two walls, which are lines with slopes $m_k$ and intercepts $v_k$ for $k=1,2$, so with $e_t=(e_{t,1},e_{t,2})$ the wall constraints use
\[
h_{\mathrm{wall},k}(x)=\sum_{t=1}^{15}\bigl(e_{t,2}-m_ke_{t,1}-v_k\bigr)_+^2.
\]
To keep a plan from heading into a nearby wall, we also penalize the direction of every edge of the measured path $e_0,\ldots,e_{15}$ and of the desired path $e^{\mathrm{des}}_0,\ldots,e^{\mathrm{des}}_{15}$, through
\[
h_{\mathrm{dir},k}(x)=w\,r_{\mathrm{dir}}^2\sum_{\mathrm{edges}}\exp\bigl(-(\kappa_k)_+/r_{\mathrm{dir}}\bigr)\bigl(n_k^Tu\bigr)_+^2,
\]
where $u$ is the unit direction of the edge, $\kappa_k$ is its clearance from wall $k$, and $n_k$ is the unit normal of the wall that points out of the funnel, with weight $w=0.01$ and range $r_{\mathrm{dir}}=0.10\,\mathrm{m}$.
The obstacles are the disk, with radius $0.05\,\mathrm{m}$, and the pillars, with radius $0.025\,\mathrm{m}$.
An edge can cross an obstacle between two waypoints that lie outside it, so for each obstacle, with center $\bar e$ and radius $r_{\mathrm{ob}}$, we constrain both the waypoints and the edges, through
\begin{align*}
h_{\mathrm{wp}}(x)&=\sum_{t=1}^{15}\bigl(r_{\mathrm{ob}}-\|e_t-\bar e\|_2\bigr)_+^2,\\
h_{\mathrm{seg}}(x)&=\sum_{t=0}^{14}\Bigl[\bigl(r_{\mathrm{ob}}-\dist(\bar e,[e_t,e_{t+1}])\bigr)_+^2+\bigl(r_{\mathrm{ob}}-\dist(\bar e,[e^{\mathrm{des}}_t,e^{\mathrm{des}}_{t+1}])\bigr)_+^2\Bigr],
\end{align*}
where $[e,e']$ is the segment between $e$ and $e'$.
Lastly, the states of a plan must be consistent with its actions.
We fit an affine model $\hat o(o_t,a_t)$ of the next state to the demonstrations, and allow an error of $1\,\mathrm{mm}$ in each entry, through
\[
h_{\mathrm{dyn}}(x)=\sum_{t=0}^{14}\bigl\|\bigl(|o_{t+1}-\hat o(o_t,a_t)|-10^{-3}\bigr)_+\bigr\|_2^2,
\]
where the absolute value and the positive part are taken entrywise.
In total there are $17$ constraints, with one for each wall, two for each of the seven obstacles, and one for the dynamics.
The two heading terms are penalties and not constraints, since the funnel narrows and every step toward the goal points into one of the two walls.
A plan is too short to reach the goal line, so we evaluate the goal only when the map is deployed.

We take $\xi=0$, so Algorithm~\ref{alg:mm} needs neither the majorizer nor the trust region.
We also drop the proximal term and use Adam for the parameters, so training is a single run of gradient descent--ascent.
Theorems~\ref{thm:outer} and~\ref{thm:inner} therefore do not cover this run, and the squared hinges are also not twice continuously differentiable, as the theorems require.
With the displacement scaled by $\frac12$, which only rescales the multipliers and the penalty weight, the Lagrangian is
\[
\tfrac12\Expect\|T_\theta(X)-X\|_2^2+\sum_{i=1}^{17}\lambda_i\Expect h_i(T_\theta(X))+10^4\sum_{k=1}^{2}\Expect h_{\mathrm{dir},k}(T_\theta(X)),
\qquad
0\le\lambda_i\le\Lambda,
\]
with one multiplier for each constraint and $\Lambda=25{,}000$.
The weight of the heading penalties stays fixed during training.
Since $w\,r_{\mathrm{dir}}^2=10^{-4}$, their effective weight on the sum over edges is $1$.
The training set has $n=40{,}000$ plans, eight from each of $5{,}000$ starts, and each iteration estimates the expectations from the plans of four starts.
The parameters take an Adam step with learning rate $10^{-4}$.
The multipliers start at $10{,}000$ and take an ascent step of size $s=1$ along an exponential moving average of the constraint values, with decay $0.99$, followed by the projection onto $[0,\Lambda]$.
Training for $20{,}000$ iterations takes $431$ seconds and $40$ MiB of memory.

Figure~\ref{fig:avoiding-push} shows eight held-out plans before and after the map.
The plans that cross the front disk are moved clear of it, and those that cross a wall are brought back inside the funnel.
After the map, none of the $800$ held-out plans, eight from each of $100$ starts, violates any of the $17$ constraints.

We then deploy the map in the MuJoCo simulator, with the receding-horizon scheme of Xu et al.~\cite{xu2025can}.
From the measured state, the policy generates a plan, the map corrects it once, and the arm executes the first eight actions before we plan again.
An episode ends at the goal line or after $200$ commands.
In all $16$ episodes the arm reaches the goal line, and its measured path stays inside the funnel and outside every obstacle, as shown in Figure~\ref{fig:avoiding-measured}.
The smallest clearance is $5\,\mathrm{mm}$ from the disk and $7\,\mathrm{mm}$ from the pillars, and the mean episode length is $63.2$ steps.
Most paths pass to the left of the disk, and the others pass to its right.

\subsection{Five-petal flower}\label{sec:fivepetal}

\begin{figure}[t]
\centering
\includegraphics[width=\textwidth]{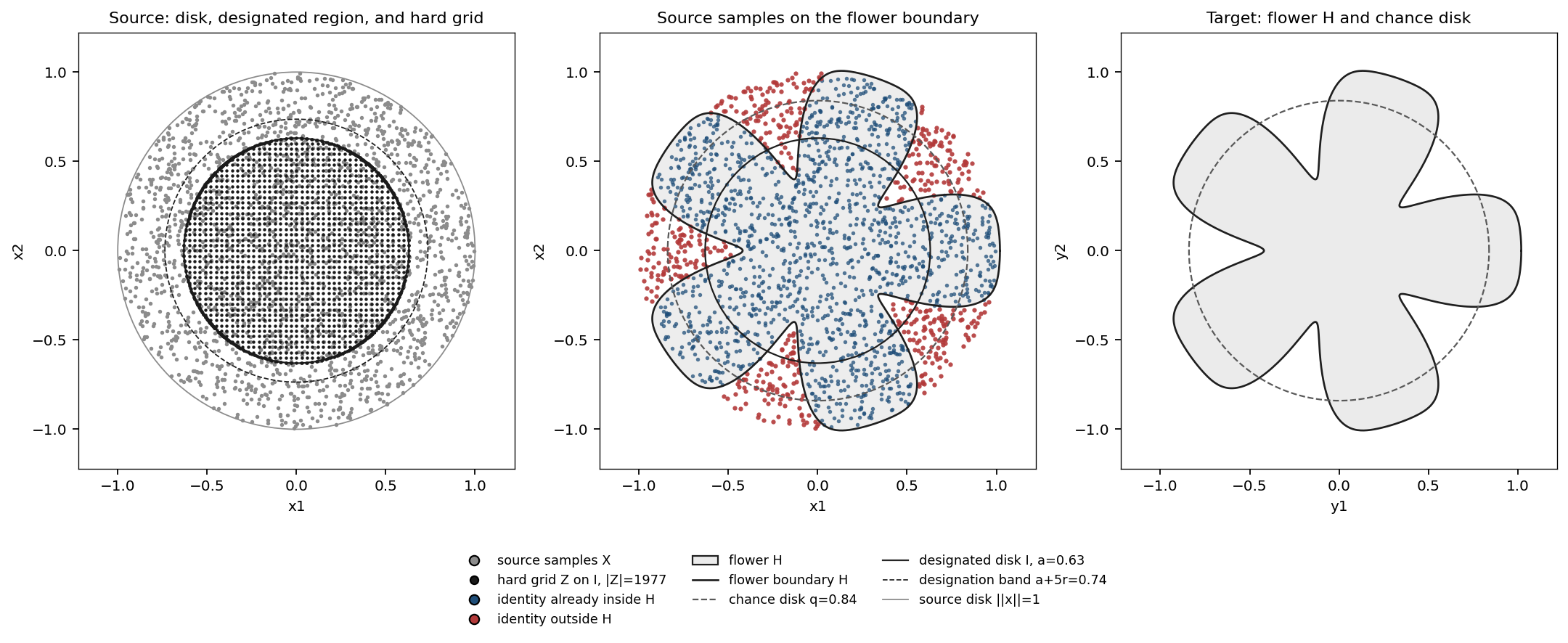}
\caption{The five-petal flower before any map is applied.
The left panel shows the source, the designated disk $\I$ with its grid $Z$, and the band of designated samples around $\I$ (dashed).
The middle panel shows source samples over the flower, with those outside it in red.
The right panel shows the flower and the boundary of $\Omega$ (dashed).}
\label{fig:fivepetal-geometry}
\end{figure}

In this task, a map must move part of a planar distribution into a nonconvex set, the five-petal flower in Figure~\ref{fig:fivepetal-geometry}.
The source $P$, the flower, the target disk $\Omega$, and the designated set $\I$ are those of Figure~\ref{fig:cells} in \Sec\ref{sec:cells}.
Unlike the robotic task, it uses every part of problem~\eqref{eq:ct}, namely a hard constraint on a designated set, a chance constraint, the entropy term, and more than one cell.
We use it to measure how much tearing lowers the displacement, and compare a map with a single cell to one with six cells.

The source $P$ is uniform on the unit disk in $\reals^2$.
The flower is the set of points whose distance from the origin is at most
\[
R(\varphi)=1.02-0.60\left(\frac{1-\cos5\varphi}{2}\right)^3,
\]
where $\varphi$ is the angle of the point, so its petals reach a radius of $1.02$ and the notches between them cut in to a radius of $0.42$.
The designated set $\I$ is the disk of radius $0.63$ about the origin, and every point of $\I$ must land in the flower, which is the hard constraint $g(T_\theta(x))\le0$ with $g(y)=\|y\|_2-R(\varphi(y))$, smoothed near the origin.
The chance constraint applies to the whole distribution, and allows at most a fraction $\delta=0.10$ of the mass to land outside the disk $\Omega=\{y\mid\|y\|_2\le0.84\}$, which cuts off the tips of the petals.
Without a map, $29.5\%$ of the samples lie outside $\Omega$, and $8.6\%$ of the designated samples lie outside the flower.
The two constraints therefore call for different corrections.
The hard constraint concerns the few points of $\I$ that start in a notch, and the chance constraint concerns the rim of the source.
Most of the mass could stay where it is, so the question is how much of it a map has to move along with the points that need correcting.

Both maps have pieces $T_j(x)=x+f_j(x)$, where $f_j$ is a three-layer network of Example~\ref{ex:mlp} with the SiLU activation.
The first map has a single cell and $1017$ parameters.
The second, which we call the torn map, has six cells and narrower networks, with $1053$ parameters in total.
Five of its pieces each map into one petal, and the sixth, the notch piece, has no hard constraint and is forbidden on $\I$.
A separate score network selects the cell of each point.

We choose the cells by Algorithm~\ref{alg:cells}, without the relabeling loop, and constrain the scores on a grid $Z$ of $1977$ points so that the notch piece never wins on $\I$.
We then fit both maps on $2048$ fresh samples.
The single map must satisfy the hard constraint on all of $Z$, and each petal piece must send the grid points near its own part of $\I$ into its petal.
We first solve with $\xi=0$, and from that solution run Algorithm~\ref{alg:mm} with $\xi=10^{-3}$, which changes the displacement by less than $10^{-3}$.
We also add a quadratic penalty on the constraint violation to stabilize the inner loop.
The margin of the hard constraint is smaller than Theorem~\ref{thm:oos} requires, so we check feasibility on held-out samples.

\begin{figure}[t]
\centering
\includegraphics[width=\textwidth]{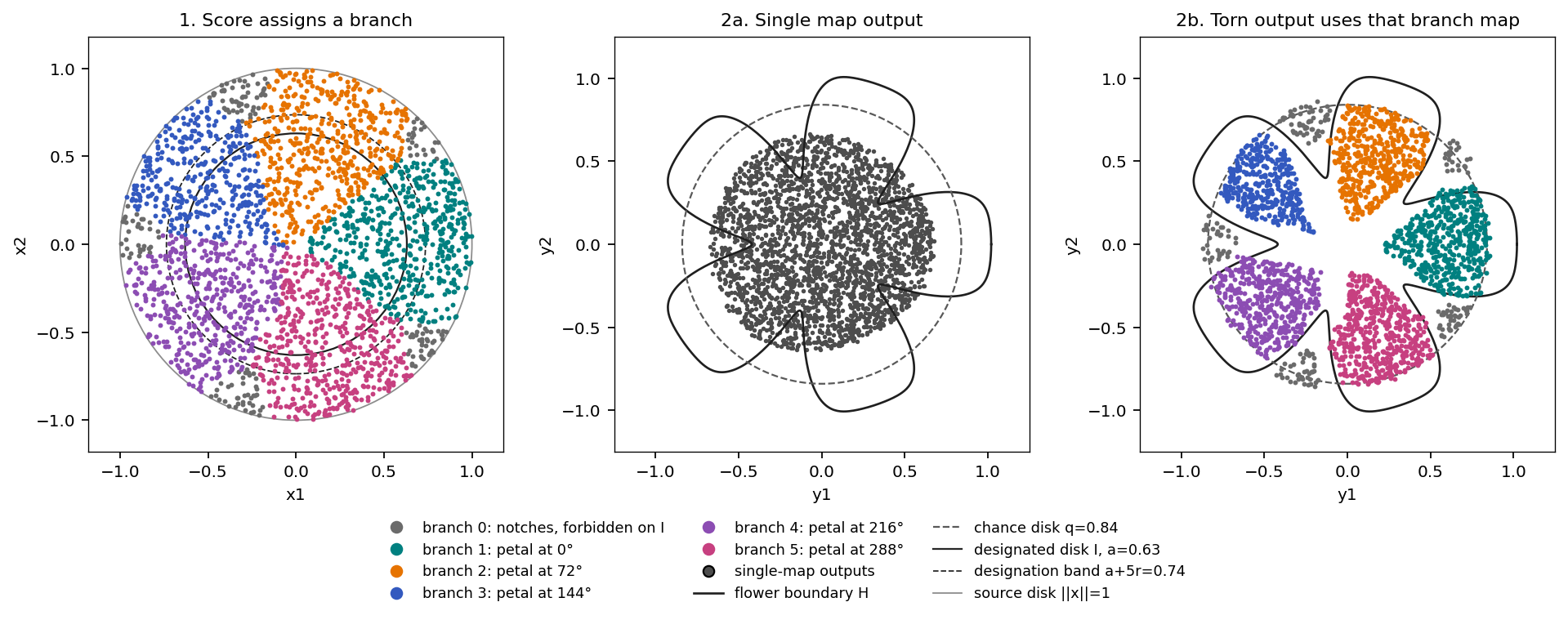}
\caption{Held-out samples under the two maps.
The left panel shows the source, colored by the cell of each sample.
The middle and right panels show the images under the single map and under the torn map, the latter in the colors of their cells.
The legend calls the pieces branches, and branch $0$ is the notch piece.}
\label{fig:fivepetal-assignment}
\end{figure}

Figure~\ref{fig:fivepetal-assignment} shows that the two maps solve the problem in different ways.
The single map shrinks the whole source toward the origin.
The notches cut into $\I$ from five sides, and a smooth map that pushes a point sideways out of a notch also drags the points around it the same way.
The map that the algorithm finds avoids this by pulling $\I$ inward until it fits between the notches.
The radius of $\I$ must then drop from $0.63$ to $0.42$, a factor of $2/3$, and scaling the whole source by $2/3$ has a displacement of $0.056$, close to the $0.057$ of the single map.
The violation of a few points in the notches therefore sets the cost for all of the mass.
The rim ends up well inside $\Omega$ as a side effect, so the chance constraint is not active.

The torn map keeps the corrections mostly local.
Its cells meet close to the notches, so points on the two sides of a notch belong to different pieces and can move apart into the two neighboring petals.
A designated point that starts in a notch only has to move sideways by about $0.1$, and the points on the rim move inward by about the same distance to meet the chance constraint, which is now active.
The notch piece helps at the rim, since the points there are free and may stay near the notches instead of being pulled into a petal.

Table~\ref{tab:fivepetal} gives the results on $10{,}000$ held-out samples of $P$, and on another $10{,}000$ samples from $\I$ for the hard constraint.
Both maps satisfy both constraints, and the displacement of the torn map is about five times smaller.
The torn map leaves $4.4\%$ of the samples outside $\Omega$ and not the full $10\%$ that is allowed, because the surrogate~\eqref{eq:surrogate} is conservative.

\begin{figure}[t]
\centering
\includegraphics[width=\textwidth]{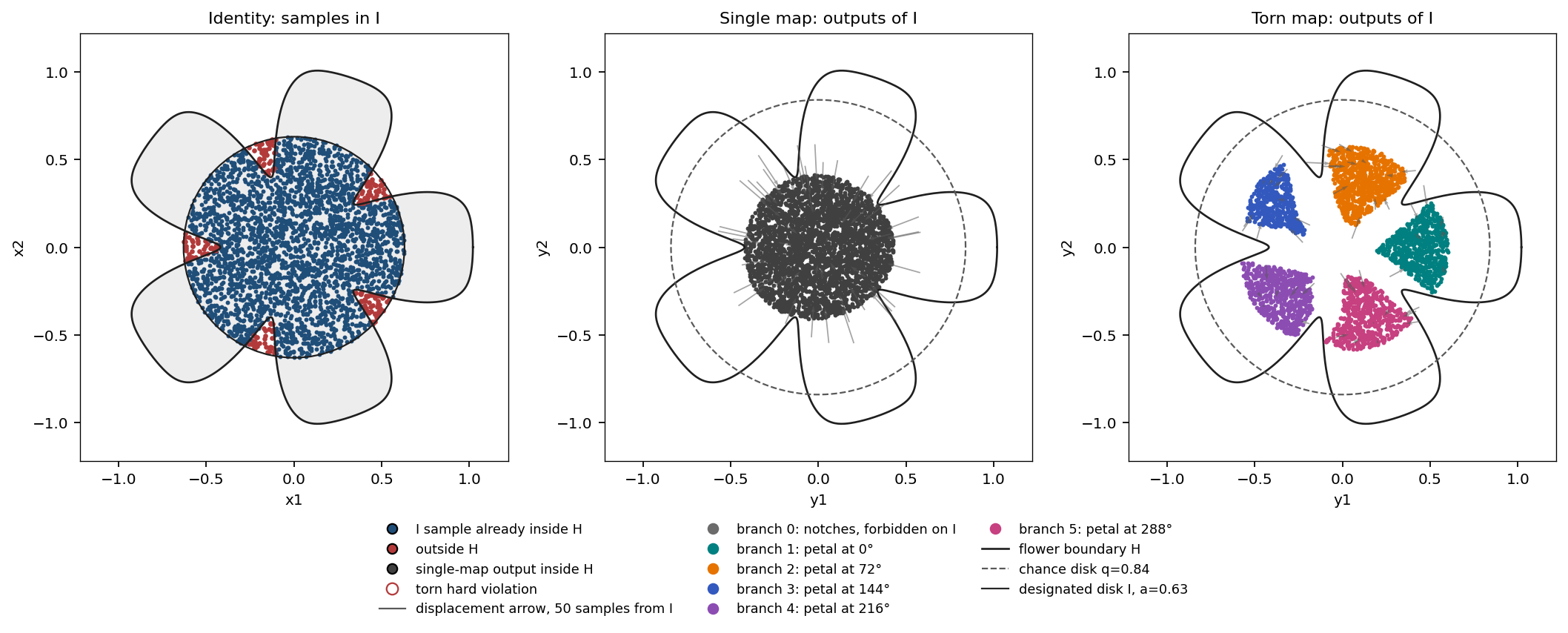}
\caption{Designated samples before any map (left), after the single map (middle), and after the torn map (right).
Samples outside the flower are red, and gray segments show the displacement of $50$ samples.}
\label{fig:fivepetal-designated}
\end{figure}

Tearing also has a cost, which Figure~\ref{fig:fivepetal-designated} shows.
The pieces pull apart at the origin and leave a gap, and samples within $0.3$ of the origin move by $0.11$ on average, compared with $0.07$ under the single map.
These points already satisfy both constraints, but each piece is smooth and moves its sector as a whole.
Over all of $\I$, the torn map still moves the samples less.

\begin{table}[t]
\centering
\caption{Held-out results for the five-petal flower.
The displacement is $\Expect\|T_\theta(X)-X\|_2^2$, over all samples and over the designated ones.}
\label{tab:fivepetal}
\begin{tabular}{lcccc}
\toprule
 & \multicolumn{2}{c}{Displacement} & Outside $\Omega$ & Outside the flower \\
Map & all & on $\I$ & (all) & (on $\I$) \\
\midrule
Identity & $0$ & $0$ & $0.295$ & $0.086$ \\
Single & $0.0574$ & $0.0229$ & $0$ & $0$ \\
Torn & $0.0113$ & $0.0070$ & $0.044$ & $0$ \\
\bottomrule
\end{tabular}
\end{table}

Both maps also satisfy both constraints in two further runs with new samples.
Over the three runs, the displacement averages $0.0573$ for the single map and $0.0117$ for the torn map, and the torn map has the smaller one in every run.
Both problems are nonconvex, so neither map is guaranteed to be a global minimizer, but the comparison suggests when tearing is worth it.
When the allowed set cuts into the region that must be mapped into it, a single smooth map can pay for a local violation with a global contraction, while a map with several cells can keep the correction local.

\section{Conclusion}\label{sec:discussion}

We develop a framework for transport maps that correct the samples of a pretrained generative model under new constraints and leave the model unchanged.
The maps only need to be Lipschitz on each of finitely many cells, so they can tear between separated targets, and an entropy term keeps them from collapsing mass.
To compute them, we propose a proximal majorize--minimize method that finds stationary points at the rate $O(1/k)$, even for nonconvex constraints and families that are nonlinear in their parameters.
The method imposes the constraints at finitely many points and samples, and explicit margins extend them to the whole designated set and, with high probability, to the original distribution.
In the experiments, the map corrects the plans of a pretrained robotic policy, and on the five-petal flower, tearing lowers the displacement by a factor of about five.

\section*{Acknowledgment}
This work is partially supported by NSF CMMI-2112533, the Coca-Cola Foundation, and by a grant of access to OpenAI models through the ChatGPT for Academic Researchers program.

\section*{AI Disclosure Statement}
Generative AI assisted with algorithms, proofs, simulation and analysis code, literature searches, writing and figures.

\bibliography{bibliography}

\appendix

\section{Proofs}\label{app:proofs}

The proofs of the results in the main text are grouped by section.

\subsection{Proofs for \Sec\ref{sec:problem}}\label{app:entropy}

\begin{proof}[Proof of Proposition~\ref{prop:collapse}]
Let $T$ solve~\eqref{eq:exact}, and let $G=\{g\le0\}$.
We first show that, for almost every $x$, $T(x)$ is as close to $x$ as possible among the points that satisfy the same constraints.
For $x\in\X$, let $S(x)$ be the closed set of all $y$ with $y\in\Omega$ if $T(x)\in\Omega$, and with $y\in G$ if $x\in\I$.
This set contains $T(x)$, so a point $T'(x)$ of $S(x)$ nearest to $x$ satisfies $\|T'(x)-x\|_2\le\|T(x)-x\|_2$, and we can choose these points measurably in $x$~\cite[Theorem~14.37]{rockafellar1998}.
The map $T'$ satisfies both constraints, and its displacement is finite, since $\X$ is compact and $S(x)$ takes at most four values, none of them empty.
Since $T$ is optimal, $T(x)$ is therefore also a point of $S(x)$ nearest to $x$ for almost every $x$.

Now let $N=\{x\notin\Omega\mid T(x)\in\Omega\}$.
At least the mass $1-\delta$ ends in $\Omega$, and at most $P(\Omega)$ of it starts there, so $P(N)\ge1-\delta-P(\Omega)>0$.
For $x\in N$, the set $S(x)$ is either $\Omega$ or $\Omega\cap G$, and it does not contain $x$, so its points nearest to $x$ lie on its boundary, which is part of $\partial\Omega\cup\partial G$.
Hence $T_\#P(\partial\Omega\cup\partial G)\ge P(N)$, and since $\partial\Omega\cup\partial G$ has Lebesgue measure zero, $T_\#P$ has no density.
\end{proof}

\begin{proof}[Proof of Proposition~\ref{prop:ent}]
The sum $\mathcal S(T)$ is well defined, since $\log p(X)$ is integrable, $|\det DT|$ is bounded, and $V$ is bounded below by an affine function.
For every piece $T_j$ and every Borel function $u\ge0$ on $\reals^d$, the area formula~\cite[Theorem~3.9]{evans2015measure} states that
\[
\int u(x)\,|\det DT_j(x)|\,dx=\int\sum_{x\in T_j^{-1}(y)}u(x)\,dy.
\]
Let $Z$ be the set where $\det DT$ vanishes.
With $u=\ones_{Z\cap C_j}$, the left side is zero, so $T(Z)$ is a null set.
Hence, if $P(Z)>0$, then $T_\#P$ has no density, and $\mathcal E(T)=+\infty$.

Now let $P(Z)=0$, so that $p=0$ almost everywhere on $Z$.
For a Borel function $f\ge0$, the area formula with $u(x)=\ones_{C_j\setminus Z}(x)\,f(x,T_j(x))\,p(x)/|\det DT_j(x)|$, summed over $j$, gives
\[
\Expect f(X,T(X))=\int\sum_{x\in T^{-1}(y)}f(x,y)\,\frac{p(x)}{|\det DT(x)|}\,dy,
\]
where the sum is over the preimages with $p(x)>0$, which lie outside $Z$ for almost every $y$, since the pieces map null sets to null sets.
When $f$ depends on $y$ alone, this shows that $T_\#P$ has the density $q(y)=\sum_{x\in T^{-1}(y)}p(x)/|\det DT(x)|$.
For general $f$, it shows that given $T(X)=y$, the point $X$ equals the preimage $x$ with probability $w(x)=p(x)/(|\det DT(x)|\,q(y))$.
Since $\log q(T(x))=\log p(x)-\log|\det DT(x)|-\log w(x)$,
\[
\mathcal E(T)=\Expect\log q(T(X))+\Expect V(T(X))=\mathcal S(T)-\Expect\log w(X).
\]
The last term is the conditional entropy $H(X\mid T(X))$, which is nonnegative since $w\le1$, and zero if and only if $w(X)=1$ almost surely.
In that case, $T$ is injective on the set where $w=1$, since the weights of the preimages of a point add up to one.
Conversely, if $T$ is injective on a set of full measure, then $p=0$ almost everywhere outside it, so almost every $y$ has at most one preimage with $p(x)>0$, and its weight is one.
\end{proof}

\begin{proof}[Proof of Proposition~\ref{prop:mm}]
(a) We use the inequality of Ostrowski and Taussky~\cite{ostrowski1951},
\begin{equation}\label{eq:ot}
\det M\ge\det\sym M\qquad\text{for every $M\in\reals^{d\times d}$ with $\sym M\succ0$}.
\end{equation}
To see why it holds, let $N=\sym M$, and write $\det M=\det N\det(I+K)$ with the skew-symmetric matrix $K=N^{-1/2}(M-N)N^{-1/2}$.
The eigenvalues of $K$ are zero or come in pairs $\pm it_l$, so $\det(I+K)$ is a product of factors $1+t_l^2\ge1$.

Since $\mathcal S(\hat T)<\infty$, $\log|\det D\hat T(X)|$ is integrable, so $D\hat T(x)$ is invertible for $P$-almost every $x$.
For such an $x$, let $M=D\hat T(x)^{-1}DT(x)$.
Then
\[
-\log|\det DT(x)|=-\log|\det D\hat T(x)|-\log|\det M|\le-\log|\det D\hat T(x)|-\log\det\sym M,
\]
by~\eqref{eq:ot} if $\sym M\succ0$, and because the right side is $+\infty$ otherwise.
Both sides are bounded below, since $|\det DT|$ is bounded, so taking expectations gives $\mathcal S(T)\le\mathcal S_{\hat T}(T)$.
At $T=\hat T$, $M=I$, and equality holds.

(b) With fixed cells, $DT(x)$ is linear in the pieces, and so is $\sym(D\hat T(x)^{-1}DT(x))$.
The volume term of the majorizer is therefore convex, since $-\log\det$ is convex on positive definite matrices, and the potential is $\nu$-convex because $V$ is.
\end{proof}

\subsection{Proofs for \Sec\ref{sec:convergence}}\label{app:convergence}

We begin with Assumption~\ref{ass:iter}, which the following lemma establishes for the empirical distribution.

\begin{lemma}[Invertibility along the iterates]\label{lem:gamma}
Let Assumptions~\ref{ass:constraints}--\ref{ass:ref} hold, let $P$ be the empirical distribution of $X_1,\ldots,X_n$, with a finite constant in place of $\Expect\log p(X)$, and let $\xi>0$ and $\Phi(\theta^0)<\infty$.
If each step of Algorithm~\ref{alg:mm} is solved exactly, then Assumption~\ref{ass:iter} holds with
\[
\Gamma=b^{nd-1}\exp\bigl(n(\Phi(\theta^0)-c_0)/\xi\bigr),
\qquad
c_0=\inf_{\theta\in\Theta}\Phi_0(\theta)+\xi\Expect\log p(X).
\]
With the inexact steps of Lemma~\ref{lem:inexact}, whose errors add up to at most $E$, it holds with $\Phi(\theta^0)+E$ in place of $\Phi(\theta^0)$.
\end{lemma}

\begin{proof}
We consider inexact steps, which include exact steps with $E=0$.
We first show that every $\theta\in\Theta$ with $\Phi(\theta)\le\Phi(\theta^0)+E$ lies in $\Theta_\Gamma$.
For such a $\theta$, since $\Phi(\theta)=\Phi_0(\theta)+\xi\mathcal S^{\mathrm{vol}}(T_\theta)$,
\[
-\sum_{i=1}^n\log|\det DT_\theta(X_i)|\le\frac{n(\Phi(\theta^0)+E-c_0)}\xi.
\]
Each term of the sum is at least $-d\log b$, since $|\det DT_\theta|\le b^d$, so each term is at most $n(\Phi(\theta^0)+E-c_0)/\xi+(n-1)d\log b$.
The smallest singular value of $DT_\theta(X_i)$ is at least $|\det DT_\theta(X_i)|/b^{d-1}$, since the others are at most $b$, so $\|DT_\theta(X_i)^{-1}\|_2\le b^{d-1}/|\det DT_\theta(X_i)|\le\Gamma$ for every $i$.

It remains to show that $\Phi(\theta^k)\le\Phi(\theta^0)+E$ for every $k$, which holds for $k=0$.
If it holds for $\theta^0,\ldots,\theta^k$, then $\theta^k\in\Theta_\Gamma$, and by Proposition~\ref{prop:mm}(a), $\mathcal M_k$ lies above $\Phi$ and equals it at $\theta^k$.
With the error $\varepsilon_k$ of the step, this gives $\Phi(\theta^{k+1})\le\mathcal M_k(\theta^{k+1})\le\mathcal M_k(\theta^k)+\varepsilon_k=\Phi(\theta^k)+\varepsilon_k$, and since the errors add up to at most $E$, the claim holds for $\theta^{k+1}$.
\end{proof}

The remaining proofs use bounds on the second derivatives of the step in the parameters.
We write the step Lagrangian as $f^k_\beta=\phi_\beta+\xi\hat{\mathcal S}_k+\frac{\hat\rho}2\|\cdot-\theta^k\|_2^2$, where
\[
\phi_\beta(\theta)=\Expect\|T_\theta(X)-X\|_2^2+\xi\Expect V(T_\theta(X))+\langle\beta,c(T_\theta)\rangle,
\qquad
\hat{\mathcal S}_k(\theta)=\mathcal S_{T^k}(T_\theta)-\Expect V(T_\theta(X)).
\]
The part $\hat{\mathcal S}_k$ is the volume term of the majorizer, whose second derivatives we bound in the proof of Theorem~\ref{thm:convexity}.
It is well defined because $\theta^k\in\Theta_\Gamma$ gives $|\det DT^k(X)|\ge\Gamma^{-d}$ almost surely, so $\mathcal S(T^k)$ is finite, as Proposition~\ref{prop:mm} requires of the anchor.
The part $\phi_\beta$ does not depend on $k$, and $\Phi_0=\max_{\beta\in\mathcal K}\phi_\beta$ on $\Theta$.

The second derivatives of $\phi_\beta$ follow from the chain rule.
Each piece is continuous in $(\theta,x)$ on the compact set $\Theta\times\overline{C_j}$, so for $\theta$ near $\Theta$, the images $T_\theta(x)$ stay in a compact subset of the open set of Assumption~\ref{ass:ref}.
Hence $\phi_\beta$ is twice continuously differentiable near $\Theta$, and we may differentiate under the expectation.
The Hessian of $y\mapsto\|y-x\|_2^2+\lambda h(y)+\xi V(y)$ has its eigenvalues between $-\rho$ and $2+\Lambda\ell_h+\xi\ell_V$, and its gradient at $y=T_\theta(x)$ has norm at most $M_F$ in $L^2(P)$.
With the bounds of Assumption~\ref{ass:param} and $\sum\alpha_{jz}\le A$, every $\theta\in\Theta$, $\beta\in\mathcal K$, and $w\in\reals^{n_\theta}$ satisfy
\begin{equation}\label{eq:phicurv}
-\rho_1\|w\|_2^2\le\nabla^2\phi_\beta(\theta)[w,w]\le L_1\|w\|_2^2,
\end{equation}
where
\begin{align*}
\rho_1&=\rho\chi_0^2+M_F\chi_2+A(\rho_g\chi_0^2+M_g\chi_2),\\
L_1&=(2+\Lambda\ell_h+\xi\ell_V)\chi_0^2+M_F\chi_2+A(\ell_g\chi_0^2+M_g\chi_2).
\end{align*}
Hence $\phi_\beta+\frac{\rho_1}2\|\cdot\|_2^2$ is convex on $\Theta$ for every $\beta\in\mathcal K$, and so is the maximum $\Phi_0+\frac{\rho_1}2\|\cdot\|_2^2$ of these functions.
The constant~\eqref{eq:constants} is $\rho_\Theta=\rho_1+2\xi d\Gamma\chi_3$, and we write $\mu_\Theta=\hat\rho-\rho_\Theta$ for the strong convexity modulus of the step.
Its smoothness constant is
\begin{equation}\label{eq:innerconst}
L_\Theta=\max\Bigl\{\hat\rho+L_1+\xi d(4\Gamma^2\chi_1^2+2\Gamma\chi_3),\ \chi_0\sqrt{M_h^2+|\mathcal Z|M_g^2}\Bigr\}.
\end{equation}

\begin{proof}[Proof of Theorem~\ref{thm:convexity}]
We first show that $DT_\theta$ stays invertible for $\theta\in U_k$, then bound the second derivatives of $\hat{\mathcal S}_k$ and $\gamma_k$, and finally add the bounds for $\phi_\beta$ and the proximal term.

Let $\theta\in U_k$, let $x$ be a point with $\|DT^k(x)^{-1}\|_2\le\Gamma$, which holds almost surely at $x=X$, and let $M=DT^k(x)^{-1}DT_\theta(x)$ and $N=\sym M$.
By Assumption~\ref{ass:param}, $\|DT_\theta(x)-DT^k(x)\|_2\le\chi_1\|\theta-\theta^k\|_2$, so $\|M-I\|_2\le\Gamma\chi_1\delta_\Gamma=\frac12$.
Hence $\|M^{-1}\|_2\le2$ and $N\succeq\frac12I$, and~\eqref{eq:ot} gives $\det M>0$.
Since $DT_\theta(x)=DT^k(x)M$, every $\theta\in U_k$ satisfies, almost surely,
\begin{equation}\label{eq:inv}
\|DT_\theta(X)^{-1}\|_2\le2\Gamma
\qquad\text{and}\qquad
\sign\det DT_\theta(X)=\sign\det DT^k(X).
\end{equation}

The potential cancels in $\gamma_k(\theta)$, which is the expectation of $\log\det M-\log\det N$ at $x=X$, and $\hat{\mathcal S}_k(\theta)$ is that of $-\log\det N$ up to a constant.
Since $\|M-I\|_2<1$ still holds when $\|\theta-\theta^k\|_2<2\delta_\Gamma$, both functions are twice continuously differentiable near $U_k$, and we may differentiate under the expectation.
Let $M'$ and $M''$ be the first and second derivatives of $M$ along a direction $w$, for which $\|M'\|_2\le\Gamma\chi_1\|w\|_2$ and $\|M''\|_2\le\Gamma\chi_3\|w\|_2^2$, and let $N'=\sym M'$ and $N''=\sym M''$.
The second derivatives of $-\log\det N$ and $\log\det M$ along $w$ are
\[
\Tr\bigl((N^{-1}N')^2\bigr)-\Tr(N^{-1}N'')
\qquad\text{and}\qquad
-\Tr\bigl((M^{-1}M')^2\bigr)+\Tr(M^{-1}M'').
\]
Since $|\Tr K|\le d\|K\|_2$ for every $K\in\reals^{d\times d}$, the traces of the squares are at most $4d\Gamma^2\chi_1^2\|w\|_2^2$ in absolute value, and the other two are at most $2d\Gamma\chi_3\|w\|_2^2$.
The first trace is also nonnegative, since it equals $\Tr((N^{-1/2}N'N^{-1/2})^2)$.
Hence, for every $\theta\in U_k$,
\begin{equation}\label{eq:volcurv}
\begin{gathered}
-2d\Gamma\chi_3\|w\|_2^2\le\nabla^2\hat{\mathcal S}_k(\theta)[w,w]\le(4d\Gamma^2\chi_1^2+2d\Gamma\chi_3)\|w\|_2^2,\\
\bigl|\nabla^2\gamma_k(\theta)[w,w]\bigr|\le L_\gamma\|w\|_2^2.
\end{gathered}
\end{equation}

(a) Adding~\eqref{eq:phicurv}, $\xi$ times the first line of~\eqref{eq:volcurv}, and the second derivative $\hat\rho\|w\|_2^2$ of the proximal term gives
\begin{equation}\label{eq:hess}
\mu_\Theta\|w\|_2^2\le\nabla^2f^k_\beta(\theta)[w,w]\le L_\Theta\|w\|_2^2
\qquad\text{for all $\theta\in U_k$ and $\beta\in\mathcal K$}.
\end{equation}
Since $U_k$ is convex, $f^k_\beta$ is strongly convex on it with modulus $\mu_\Theta$, and so is the maximum $\mathcal M_k$ of these functions over $\beta\in\mathcal K$.

(b) At $\theta^k$, $M=N=I$, so $\gamma_k$ vanishes, and so does its gradient, since $\log\det M$ and $\log\det N$ both have the first derivative $\Tr M'$ there.
Integrating the bound on $\nabla^2\gamma_k$ along the segment from $\theta^k$ to $\theta$, which lies in $U_k$, gives both upper bounds, and $\gamma_k\ge0$ by Proposition~\ref{prop:mm}(a).
The last claim follows from $\mathcal M_k(\theta)-\Phi(\theta)=\xi\gamma_k(\theta)+\frac{\hat\rho}2\|\theta-\theta^k\|_2^2$.
\end{proof}

\begin{proof}[Proof of Theorem~\ref{thm:outer}]
(a) By Theorem~\ref{thm:convexity}(a), $\mathcal M_k$ is strongly convex on the compact convex set $U_k$, and it is continuous, as a maximum over the compact set $\mathcal K$ of functions that are continuous in $\theta$ and $\beta$, so it has a unique minimizer.
By Proposition~\ref{prop:mm}(a), $\mathcal M_k$ is at least $\Phi$ plus the proximal term, with equality at $\theta^k$, so
\begin{equation}\label{eq:descent}
\Phi(\theta^{k+1})+\frac{\hat\rho}2\|\theta^{k+1}-\theta^k\|_2^2\le\mathcal M_k(\theta^{k+1})\le\mathcal M_k(\theta^k)=\Phi(\theta^k).
\end{equation}
The sign is preserved by~\eqref{eq:inv}, since $\theta^{k+1}\in U_k$.

(b) We show that $\theta^{k+1}$ lies in the interior of the ball $B(\theta^k,\delta_\Gamma)$, so that its optimality condition gives an element of $\partial\Phi(\theta^{k+1})$ whose norm is at most a constant times the length of the step.
By~\eqref{eq:descent} and the condition on $\hat\rho$, $\|\theta^{k+1}-\theta^k\|_2^2\le2(\Phi(\theta^0)-\Phi_{\inf})/\hat\rho<\delta_\Gamma^2$, so $\theta^{k+1}$ is a local minimizer over $\Theta$ of $\mathcal M_k=\Phi_0+\xi\hat{\mathcal S}_k+\frac{\hat\rho}2\|\cdot-\theta^k\|_2^2$.
The last two terms are differentiable at $\theta^{k+1}$, so by Definition~\ref{def:stationary}, $-\xi\nabla\hat{\mathcal S}_k(\theta^{k+1})-\hat\rho(\theta^{k+1}-\theta^k)\in\partial\Phi_0(\theta^{k+1})$.
Since $\mathcal S^{\mathrm{vol}}(T_\theta)=\hat{\mathcal S}_k(\theta)-\gamma_k(\theta)$, adding $\xi$ times its gradient gives
\begin{equation}\label{eq:subgrad}
-\xi\nabla\gamma_k(\theta^{k+1})-\hat\rho(\theta^{k+1}-\theta^k)\in\partial\Phi(\theta^{k+1}).
\end{equation}
By Theorem~\ref{thm:convexity}(b), this vector has norm at most $(\hat\rho+\xi L_\gamma)\|\theta^{k+1}-\theta^k\|_2$.
Summing~\eqref{eq:descent} over the first $k$ steps gives $\sum_{i<k}\|\theta^{i+1}-\theta^i\|_2^2\le2(\Phi(\theta^0)-\Phi_{\inf})/\hat\rho$, and the rate follows because the smallest of the $k$ terms is at most their average.

(c) This part needs only Assumptions~\ref{ass:constraints}--\ref{ass:ref} and a point $\theta\in\Theta_{\Gamma'}$ with $\Gamma'>0$.
Let $\Lag(T,\beta)=\Expect\|T(X)-X\|_2^2+\xi\mathcal S(T)+\langle\beta,c(T)\rangle$ be the Lagrangian of~\eqref{eq:ct} with $\mathcal S$ in place of $\mathcal E$, so that $\Lag(T_\theta,\beta)=\phi_\beta(\theta)+\xi\mathcal S^{\mathrm{vol}}(T_\theta)$, and let $N_\Theta(\theta)$ be the normal cone of $\Theta$ at $\theta$.
The maximizers $\beta$ of $\phi_\beta(\theta)$, that is, of $\langle\beta,c(T_\theta)\rangle$ over $\mathcal K$, form a convex set, and $\nabla\phi_\beta(\theta)$ is affine in $\beta$.
By the rules for a maximum of smooth functions and for a sum~\cite[Theorem~10.31 and Corollary~10.9]{rockafellar1998}, $\partial\Phi_0(\theta)$ is therefore the set of vectors $\nabla\phi_\beta(\theta)+v$, where $\beta$ is one of these maximizers and $v\in N_\Theta(\theta)$.
Adding $\xi\nabla_\theta\mathcal S^{\mathrm{vol}}(T_\theta)$, we find that $\theta$ is stationary if and only if
\begin{equation}\label{eq:kkt}
0\in\nabla_\theta\Lag(T_\theta,\beta)+N_\Theta(\theta)
\qquad\text{for some maximizer $\beta$ of $\langle\beta,c(T_\theta)\rangle$ over $\mathcal K$}.
\end{equation}
If $T_\theta$ is feasible, then $c(T_\theta)\le0$ and $\beta\ge0$, so this maximum is zero, and the product of each multiplier with its constraint value vanishes.
Hence $\theta$ is a KKT point with the multipliers $\beta\in\mathcal K$.
\end{proof}

Under a mild condition on the functions in the problem, the iterates converge as a whole sequence.

\begin{proposition}[Convergence of the whole sequence]\label{prop:limit}
Let the assumptions of Theorem~\ref{thm:outer} hold, let $P$ be the empirical distribution, and let $(\theta,x)\mapsto T_{\theta,j}(x)$, $(\theta,x)\mapsto DT_{\theta,j}(x)$, $h$, $g$, $V$, and $\Theta$ be definable in the o-minimal structure $\reals_{\mathrm{an},\exp}$.
Then $\theta^k$ converges to a stationary point.
\end{proposition}

The condition covers the logistic, $\tanh$, softplus, and SiLU activations, polynomial and norm constraints, and the surrogate~\eqref{eq:surrogate}~\cite{vandendries1994elementary}.

\begin{proof}
We verify the conditions of the convergence theorem~\cite[Theorem~2.9]{attouch2013convergence} for descent methods.
The iterates are bounded, since $\Theta$ is compact, and they satisfy the decrease~\eqref{eq:descent}.
By~\eqref{eq:subgrad} and Theorem~\ref{thm:convexity}(b), $\partial\Phi(\theta^{k+1})$ has an element of norm at most $(\hat\rho+\xi L_\gamma)\|\theta^{k+1}-\theta^k\|_2$.
Near each point of $\Theta_\Gamma$, $\Phi$ is the sum of a weakly convex function and a continuously differentiable one, so $\partial\Phi$ is its limiting subdifferential~\cite[Proposition~8.12 and Exercise~8.8(c)]{rockafellar1998}, which is the one used in the theorem.
The iterates lie in $\Theta_\Gamma$, which is closed since $P$ is finitely supported, and $\Phi$ is continuous on $\Theta_\Gamma$, since $|\det DT_\theta(X_i)|$ is bounded away from zero there.
The function $\Phi$ is also lower semicontinuous, since $\Theta$ is closed and the volume term is continuous in $\theta$ with values in $(-\infty,\infty]$.

Lastly, $\Phi$ is built from finitely many functions definable in $\reals_{\mathrm{an},\exp}$ by sums, positive parts, maxima, $\log|\det(\cdot)|$, and the indicator of $\Theta$.
It is therefore definable and satisfies the Kurdyka--{\L}ojasiewicz inequality at every point~\cite[Theorem~14]{bolte2007clarke}, with a concave desingularizing function~\cite[Theorem~14]{attouch2010proximal}.
The theorem then gives the convergence of $\theta^k$ to a point $\theta^\star\in\Theta_\Gamma$ with $0\in\partial\Phi(\theta^\star)$.
\end{proof}

\begin{proof}[Proof of Proposition~\ref{prop:feasible}]
The condition of the proposition means that at every $\theta\in\Theta_{\Gamma'}$ with $T_\theta$ infeasible, there is a vector $w$ in the tangent cone of $\Theta$ at $\theta$ with $\|w\|_2\le1$, along which every nonnegative entry of $c(T_\theta)$ has directional derivative at most $-\varsigma$.
Let $G$ bound the norm of the gradient of $\theta\mapsto\Expect\|T_\theta(X)-X\|_2^2+\xi\mathcal S(T_\theta)$ on $\Theta_{\Gamma'}$, for instance
\[
G=2\chi_0\sup_{\theta\in\Theta}\|T_\theta-\mathrm{id}\|+\xi\bigl(d\Gamma'\chi_1+\chi_0\sup_{\theta\in\Theta}\|\nabla V\circ T_\theta\|\bigr).
\]
We show that $\min\{\Lambda,A\}>G/\varsigma$ is large enough, a threshold that does not grow with the number of points in the sets $Z_j$.

Suppose that $\theta\in\Theta_{\Gamma'}$ is stationary with $T_\theta$ infeasible, and let $w$ be as above.
By~\eqref{eq:kkt}, some maximizer $\beta=(\lambda,\alpha)$ of $\langle\beta,c(T_\theta)\rangle$ over $\mathcal K$ has $-\nabla_\theta\Lag(T_\theta,\beta)\in N_\Theta(\theta)$, and the inner product of this normal vector with the tangent vector $w$ is at most zero.
Since $\beta$ is a maximizer, its entries are positive only where the entries of $c(T_\theta)$ are nonnegative, so
\[
0\le\langle\nabla_\theta\Lag(T_\theta,\beta),w\rangle\le G-\varsigma\Bigl(\lambda+\textstyle\sum\alpha_{jz}\Bigr).
\]
Since $T_\theta$ is infeasible, some entry of $c(T_\theta)$ is positive, and a maximizer then has $\lambda=\Lambda$ or $\sum\alpha_{jz}=A$.
The right side is therefore at most $G-\varsigma\min\{\Lambda,A\}<0$, a contradiction.
\end{proof}

\begin{proof}[Proof of Theorem~\ref{thm:inner}]
We fix $k$, write $U=U_k$ and $f_\beta=f^k_\beta$, and drop the index $k$ from the inner iterates.
For $\beta\in\mathcal K$, let $\theta^\star(\beta)$ be the unique minimizer of the strongly convex function $f_\beta$ over $U$, and let $\mathcal D(\beta)=f_\beta(\theta^\star(\beta))$ be the dual function.
The inner loop is an inexact gradient ascent on $\mathcal D$, which uses $c(T_{\theta^t})$ in place of the gradient $c(T_{\theta^\star(\beta^t)})$.
We first bound how fast $\theta^\star$ and $\mathcal D$ change with $\beta$, then show that a weighted sum of the dual gap and of the squared distance between $\theta^t$ and $\theta^\star(\beta^t)$ decreases at every iteration, and finally turn this decrease into the rate.

(a) By~\eqref{eq:hess}, $f_\beta$ is strongly convex with modulus $\mu_\Theta$, so for all $\beta\in\mathcal K$ and $\theta\in U$,
\begin{equation}\label{eq:qg}
f_\beta(\theta)\ge\mathcal D(\beta)+\frac{\mu_\Theta}2\|\theta-\theta^\star(\beta)\|_2^2.
\end{equation}
The multipliers enter through $f_{\beta'}(\theta)=f_\beta(\theta)+\langle c(T_\theta),\beta'-\beta\rangle$, where $c(T_\theta)$ is $L_\Theta$-Lipschitz in $\theta$ by~\eqref{eq:innerconst} and the gradient bounds of Assumptions~\ref{ass:constraints} and~\ref{ass:param}.
Let $\beta,\beta'\in\mathcal K$ and $a=\|\theta^\star(\beta')-\theta^\star(\beta)\|_2$.
Adding~\eqref{eq:qg} for $\beta$ at $\theta^\star(\beta')$ and for $\beta'$ at $\theta^\star(\beta)$ gives
\[
\mu_\Theta a^2\le\bigl\langle c(T_{\theta^\star(\beta')})-c(T_{\theta^\star(\beta)}),\beta-\beta'\bigr\rangle\le L_\Theta a\|\beta-\beta'\|,
\]
so $\theta^\star$ is $\kappa_\Theta$-Lipschitz.
The dual function satisfies
\begin{equation}\label{eq:dual}
-\frac{L_\Theta\kappa_\Theta}2\|\beta'-\beta\|^2\le\mathcal D(\beta')-\mathcal D(\beta)-\bigl\langle c(T_{\theta^\star(\beta)}),\beta'-\beta\bigr\rangle\le0.
\end{equation}
The upper bound holds because $\mathcal D(\beta')\le f_{\beta'}(\theta^\star(\beta))$.
For the lower bound, $\mathcal D(\beta')=f_{\beta'}(\theta^\star(\beta'))$ and~\eqref{eq:qg} for $\beta$ show that the difference is at least $\frac{\mu_\Theta}2a^2-L_\Theta a\|\beta'-\beta\|$, whose minimum over $a$ is the left side.

Since $\mathcal D$ is continuous, it has a maximizer $\bar\beta$ over the compact set $\mathcal K$, and we show that $\theta^\star(\bar\beta)=\bar\theta$.
Applying the lower bound in~\eqref{eq:dual} to $\bar\beta$ and $\bar\beta+\tau(\beta-\bar\beta)$, dividing by $\tau$, and letting $\tau\to0$ gives $\langle c(T_{\theta^\star(\bar\beta)}),\beta-\bar\beta\rangle\le0$ for every $\beta\in\mathcal K$, that is, $f_\beta(\theta^\star(\bar\beta))\le\mathcal D(\bar\beta)$.
Hence $\mathcal M_k(\theta^\star(\bar\beta))\le\mathcal D(\bar\beta)$, while $\mathcal M_k\ge f_{\bar\beta}\ge\mathcal D(\bar\beta)$ on $U$, so $\theta^\star(\bar\beta)$ minimizes $\mathcal M_k$ and equals $\bar\theta$.
With $f_\beta(\bar\theta)\le\mathcal D(\bar\beta)$, \eqref{eq:qg} at $\bar\theta$ gives
\begin{equation}\label{eq:growth}
\frac{\mu_\Theta}2\|\bar\theta-\theta^\star(\beta)\|_2^2\le\mathcal D(\bar\beta)-\mathcal D(\beta)
\qquad\text{for every }\beta\in\mathcal K.
\end{equation}

We now follow one iteration, with $e_t=\|\theta^t-\theta^\star(\beta^t)\|_2^2$, $\Delta_t=\beta^{t+1}-\beta^t$, and $G_t=\mathcal D(\bar\beta)-\mathcal D(\beta^t)$.
By~\eqref{eq:hess} and $\eta=1/L_\Theta$, the gradient step on $f_{\beta^t}$ contracts distances in $U$ by the factor $1-1/\kappa_\Theta$, and the projection onto $U$ does not increase them.
Since $\theta^\star(\beta^t)$ is a fixed point of the projected step, $\|\theta^{t+1}-\theta^\star(\beta^t)\|_2^2\le(1-1/\kappa_\Theta)e_t$.
Moving from $\theta^\star(\beta^t)$ to $\theta^\star(\beta^{t+1})$ adds a distance of at most $\kappa_\Theta\|\Delta_t\|$, so by $(a_1+a_2)^2\le(1+\frac1{2\kappa_\Theta})a_1^2+(1+2\kappa_\Theta)a_2^2$ and $\kappa_\Theta\ge1$,
\begin{equation}\label{eq:track}
e_{t+1}\le\Bigl(1-\frac1{2\kappa_\Theta}\Bigr)e_t+3\kappa_\Theta^3\|\Delta_t\|^2.
\end{equation}
For the multipliers, the projection that defines $\beta^{t+1}$ gives
\begin{equation}\label{eq:proj}
\langle c(T_{\theta^t}),\beta-\beta^{t+1}\rangle\le\frac1s\langle\Delta_t,\beta-\beta^{t+1}\rangle
\qquad\text{for every }\beta\in\mathcal K,
\end{equation}
and $\beta=\beta^t$ gives $\langle c(T_{\theta^t}),\Delta_t\rangle\ge\|\Delta_t\|^2/s$.
Replacing $c(T_{\theta^\star(\beta^t)})$ by $c(T_{\theta^t})$ in the lower bound of~\eqref{eq:dual} costs at most $L_\Theta\sqrt{e_t}\,\|\Delta_t\|\le\frac{sL_\Theta^2}2e_t+\frac1{2s}\|\Delta_t\|^2$, so
\[
G_{t+1}\le G_t-\Bigl(\frac1{2s}-\frac{L_\Theta\kappa_\Theta}2\Bigr)\|\Delta_t\|^2+\frac{sL_\Theta^2}2e_t.
\]
The dual gap may therefore increase with the error $e_t$, and we compensate for this with the weighted sum $\Psi_t=G_t+\omega e_t$, where $\omega=2sL_\Theta^2\kappa_\Theta$.
The condition $s\le1/(8L_\Theta\kappa_\Theta^2)$ gives $L_\Theta\kappa_\Theta\le1/(8s)$ and $3\omega\kappa_\Theta^3\le3/(32s)$, so adding $\omega$ times~\eqref{eq:track} gives
\begin{equation}\label{eq:lyap}
\Psi_{t+1}\le\Psi_t-\frac{sL_\Theta^2}2e_t-\frac1{8s}\|\Delta_t\|^2.
\end{equation}

For the rate, we bound $\Psi_t$ by the terms that~\eqref{eq:lyap} subtracts.
By the upper bound in~\eqref{eq:dual},
\begin{align*}
G_t&\le\bigl\langle c(T_{\theta^\star(\beta^t)}),\bar\beta-\beta^t\bigr\rangle\\
&=\bigl\langle c(T_{\theta^\star(\beta^t)})-c(T_{\theta^t}),\bar\beta-\beta^t\bigr\rangle+\bigl\langle c(T_{\theta^t}),\bar\beta-\beta^{t+1}\bigr\rangle+\bigl\langle c(T_{\theta^t}),\Delta_t\bigr\rangle.
\end{align*}
The set $\mathcal K$ and the constraint values are bounded, so the first term is at most a constant times $\sqrt{e_t}$, and with~\eqref{eq:proj} at $\bar\beta$, the other two are at most a constant times $\|\Delta_t\|$.
Since $U$ is bounded, $e_t$ is also at most a constant times $\sqrt{e_t}$.
Hence $\Psi_t^2$ is at most a constant times $e_t+\|\Delta_t\|^2$, and by~\eqref{eq:lyap}, there is a constant $C$ with
\[
\Psi_t^2\le C(\Psi_t-\Psi_{t+1}).
\]
None of these constants depends on $k$.
As long as $\Psi_{t+1}>0$, dividing by $C\Psi_t\Psi_{t+1}$ gives $1/\Psi_{t+1}-1/\Psi_t\ge1/C$, so $\Psi_t\le C/t$ for every $t\ge1$.
By~\eqref{eq:growth}, $\|\theta^t-\bar\theta\|_2^2\le2e_t+\frac4{\mu_\Theta}G_t\le(\frac2\omega+\frac4{\mu_\Theta})\Psi_t$, so part~(a) holds with $Q=(\frac2\omega+\frac4{\mu_\Theta})C$.

(b) A KKT point of~\eqref{eq:step} with multipliers in $\mathcal K$ is a pair $(\theta^\circ,\beta^\circ)\in U\times\mathcal K$ for which $T_{\theta^\circ}$ is feasible, $\langle\beta^\circ,c(T_{\theta^\circ})\rangle=0$, and $\langle\nabla f_{\beta^\circ}(\theta^\circ),\theta-\theta^\circ\rangle\ge0$ for every $\theta\in U$.
Since $f_{\beta^\circ}$ is convex on $U$, $\theta^\circ$ minimizes it, so for every $\theta\in U$,
\[
\mathcal M_k(\theta)\ge f_{\beta^\circ}(\theta)\ge f_{\beta^\circ}(\theta^\circ)=\mathcal M_k(\theta^\circ),
\]
where the last two terms both equal the objective of~\eqref{eq:step} at the feasible point $\theta^\circ$.
Hence $\theta^\circ=\bar\theta$, and since $\mathcal M_k$ equals the objective at every feasible point, $\bar\theta$ is the unique solution of~\eqref{eq:step}.
The constraint values are at most zero at $\bar\theta$, and they are Lipschitz in $\theta$ with constant $\chi_0M_h$ for the chance constraint and $\chi_0M_g$ for the hard constraint, so part~(a) gives the bound on the violations.
\end{proof}

Theorem~\ref{thm:outer} assumes that each step is solved exactly, and the following lemma extends it to the inexact steps that the inner loop returns.

\begin{lemma}[Inexact steps]\label{lem:inexact}
Let Assumptions~\ref{ass:constraints}--\ref{ass:ref} and~\ref{ass:iter} hold, let $\hat\rho>\max\{\rho_\Theta,\,8\Gamma^2\chi_1^2(\Phi(\theta^0)+E-\Phi_{\inf})\}$ for some $E\ge0$, and let $\bar\theta^{k+1}$ be the minimizer of $\mathcal M_k$ over $U_k$.
Suppose that the outer iterates satisfy $\theta^{k+1}\in U_k$ and $\mathcal M_k(\theta^{k+1})\le\mathcal M_k(\bar\theta^{k+1})+\varepsilon_k$ for every $k$, with $\sum_k\varepsilon_k\le E$.
Then $\Phi(\theta^{k+1})\le\Phi(\theta^k)+\varepsilon_k$, the sign of $\det DT^k(X)$ is preserved almost surely, and for every $k\ge1$,
\[
\min_{1\le i\le k}\dist\bigl(0,\partial\Phi(\bar\theta^i)\bigr)^2\le\frac{2(\hat\rho+\xi L_\gamma)^2(\Phi(\theta^0)-\Phi_{\inf}+E)}{(\hat\rho-\rho_\Theta)k}.
\]
With $E>0$ and the inner loop of Theorem~\ref{thm:inner}, $O(\epsilon^{-6})$ inner iterations in total suffice to reach some $\bar\theta^i$ with $\dist(0,\partial\Phi(\bar\theta^i))\le\epsilon$, within a distance $O(\epsilon)$ of $\theta^i$.
\end{lemma}

\begin{proof}
As in~\eqref{eq:descent}, $\Phi(\theta^{k+1})\le\mathcal M_k(\theta^{k+1})\le\mathcal M_k(\bar\theta^{k+1})+\varepsilon_k\le\mathcal M_k(\theta^k)+\varepsilon_k=\Phi(\theta^k)+\varepsilon_k$, and adding these inequalities gives $\Phi(\theta^k)\le\Phi(\theta^0)+E$ for every $k$.
The sign is preserved by~\eqref{eq:inv}.

For the rate, we apply the argument for Theorem~\ref{thm:outer}(b) to the exact minimizer.
By~\eqref{eq:descent} with $\bar\theta^{k+1}$ in place of $\theta^{k+1}$, $\|\bar\theta^{k+1}-\theta^k\|_2^2\le2(\Phi(\theta^0)+E-\Phi_{\inf})/\hat\rho<\delta_\Gamma^2$, so~\eqref{eq:subgrad} also holds for $\bar\theta^{k+1}$, which lies in $\Theta_{2\Gamma}$ by~\eqref{eq:inv}.
Hence $\dist(0,\partial\Phi(\bar\theta^{k+1}))\le(\hat\rho+\xi L_\gamma)\|\bar\theta^{k+1}-\theta^k\|_2$.
By the strong convexity of $\mathcal M_k$, $\mathcal M_k(\bar\theta^{k+1})+\frac{\mu_\Theta}2\|\bar\theta^{k+1}-\theta^k\|_2^2\le\mathcal M_k(\theta^k)=\Phi(\theta^k)$, so
\[
\Phi(\theta^{k+1})\le\mathcal M_k(\bar\theta^{k+1})+\varepsilon_k\le\Phi(\theta^k)+\varepsilon_k-\frac{\mu_\Theta}2\|\bar\theta^{k+1}-\theta^k\|_2^2.
\]
Summing over the first $k$ steps gives $\sum_{i<k}\|\bar\theta^{i+1}-\theta^i\|_2^2\le2(\Phi(\theta^0)-\Phi_{\inf}+E)/\mu_\Theta$, and the smallest of the $k$ terms is at most their average.

For the count, the gradients of $f^k_\beta$ on $U_k$ are bounded uniformly in $k$ and $\beta$, so $\mathcal M_k$ is Lipschitz on $U_k$ uniformly in $k$, and the constant $Q$ of Theorem~\ref{thm:inner}(a) does not depend on $k$ either.
After $t$ inner iterations, the error of a step is therefore $O(t^{-1/2})$.
By the rate, $K=O(\epsilon^{-2})$ steps with errors $\varepsilon_k=E/K$ suffice, and each takes $O(K^2)=O(\epsilon^{-4})$ inner iterations.
By strong convexity, $\|\theta^i-\bar\theta^i\|_2^2\le2\varepsilon_{i-1}/\mu_\Theta=O(\epsilon^2)$.
\end{proof}

\subsection{Proofs for \Sec\ref{sec:global}}\label{app:global}

\begin{proof}[Proof of Theorem~\ref{thm:global}]
As shown before the theorem, the objective $\mathcal J$ of~\eqref{eq:ctcvx}, its constraint functions, and its penalty form $\Phi_{\mathrm{id}}$ are convex on $\Theta$.
They are also continuous by dominated convergence, since $\mu_0I\preceq\sym DT_\theta(x)\preceq bI$ for every $x\in\X$, which bounds the volume term.
With exact steps, the outer loop is the proximal point method on $\Phi_{\mathrm{id}}$ with step size $1/\hat\rho$, so $\theta^k$ converges to a minimizer of $\Phi_{\mathrm{id}}$~\cite[Theorem~1]{rockafellar1976monotone} at the stated rate~\cite[Theorem~4.1]{taylor2017exact}.

It remains to show that every minimizer of $\Phi_{\mathrm{id}}$ is a global solution of~\eqref{eq:ctcvx} when $\Lambda$ and $A$ are large enough.
Let $\mathcal J^\star$ be the optimal value of~\eqref{eq:ctcvx}, let $\theta_s\in\Theta$ satisfy the constraints strictly, and let $s>0$ be such that every entry of $c(T_{\theta_s})$ is at most $-s$.
We show that $\min\{\Lambda,A\}>(\mathcal J(\theta_s)-\mathcal J^\star)/s$ is large enough, a threshold that again does not grow with the number of points in the sets $Z_j$.
Let $\theta$ minimize $\Phi_{\mathrm{id}}$, and let $v\ge0$ be its largest constraint violation.
Problem~\eqref{eq:ctcvx} has a solution, since $\Theta$ is compact, and $\Phi_{\mathrm{id}}=\mathcal J^\star$ there, so
\[
\mathcal J(\theta)+\min\{\Lambda,A\}\,v\le\Phi_{\mathrm{id}}(\theta)\le \mathcal J^\star.
\]
By the convexity of the constraints, the point $(s\theta+v\theta_s)/(s+v)$ is feasible, so by the convexity of $\mathcal J$, $(s+v)\mathcal J^\star\le s\mathcal J(\theta)+v\mathcal J(\theta_s)$.
Combining the two inequalities gives $v\,(s\min\{\Lambda,A\}-\mathcal J(\theta_s)+\mathcal J^\star)\le0$, and since the second factor is positive, $v=0$.
Hence $\theta$ is feasible with $\mathcal J(\theta)\le \mathcal J^\star$, so it is a global solution.

For the inner loop, the proof of Theorem~\ref{thm:inner} uses the anchor and the trust region only through~\eqref{eq:hess}, so the theorem applies to each step with $U_k=\Theta$ once this bound holds on $\Theta$.
We show that it holds with $\hat\rho$ in place of $\mu_\Theta$ and
\[
L_\Theta=\max\Bigl\{\hat\rho+(2+\Lambda\ell_h+\xi\ell_V+A\ell_g)\chi_0^2+\xi d\chi_1^2/\mu_0^2,\ \chi_0\sqrt{M_h^2+|\mathcal Z|M_g^2}\Bigr\}.
\]
Since $\phi_\beta$ is convex and $\chi_2=0$, \eqref{eq:phicurv} gives $0\le\nabla^2\phi_\beta(\theta)[w,w]\le(2+\Lambda\ell_h+\xi\ell_V+A\ell_g)\chi_0^2\|w\|_2^2$.
For the volume term, let $N=\sym DT_\theta(x)$, which is linear in $\theta$, and let $N'$ be its derivative along $w$, with $\|N'\|_2\le\chi_1\|w\|_2$.
The second derivative of $-\log\det N$ along $w$ is $\Tr((N^{-1}N')^2)$, which lies between $0$ and $d\chi_1^2\|w\|_2^2/\mu_0^2$, as in the proof of Theorem~\ref{thm:convexity}.
Since $N\succeq\frac{\mu_0}2I$ still holds when $\chi_1\dist(\theta,\Theta)\le\frac{\mu_0}2$, the volume term is twice continuously differentiable near $\Theta$, and adding the proximal term gives the bound.
\end{proof}

\subsection{Proofs for \Sec\ref{sec:inj}}\label{app:inj}

\begin{proof}[Proof of Theorem~\ref{thm:mono}]
(a) Let $x\in C_j$ be a point where $T_j$ is differentiable, which holds almost everywhere, and let $M=DT_j(x)$.
For $w\in\reals^d$ and small $\varepsilon>0$, strong monotonicity at $x+\varepsilon w$ and $x$ gives $(T_j(x+\varepsilon w)-T_j(x))^Tw\ge\mu_0\varepsilon\|w\|_2^2$, and dividing by $\varepsilon$ and letting $\varepsilon\to0$ gives $w^TMw\ge\mu_0\|w\|_2^2$.
Hence $\|Mw\|_2\ge\mu_0\|w\|_2$, so $\|M^{-1}\|_2\le1/\mu_0$, and $\sym M\succeq\mu_0I$, so $\det M\ge\det\sym M\ge\mu_0^d$ by~\eqref{eq:ot}.
For $t\in[0,1]$, the map $x\mapsto(1-t)x+tT_j(x)$ is strongly monotone with modulus $1-t+t\mu_0>0$, so it is injective on $C_j$, and the paths from different points of $C_j$ do not meet at time $t$.

(b) Each piece is injective by strong monotonicity, and points of different cells have different images because the images of the cells are disjoint, so $T$ is injective on $\X$.
Since $\det DT(X)\ne0$ almost surely by~(a), Proposition~\ref{prop:ent} gives $\mathcal E(T)=\mathcal S(T)$.

(c) By Assumption~\ref{ass:param}, $DT_{\theta,j}$ exists at every point of $C_j$, so the bounds in~(a) hold at every point of $\X$ for every $\theta\in\Theta$, which gives Assumption~\ref{ass:iter} with $\Gamma=1/\mu_0$.
If the images of the cells are also disjoint for every $\theta\in\Theta$, then $\mathcal S(T_\theta)=\mathcal E(T_\theta)$ on $\Theta$ by~(b), so~\eqref{eq:ct} is the same problem with $\mathcal S$ as with $\mathcal E$.
\end{proof}

\begin{proof}[Proof of Lemma~\ref{lem:inj}]
For $x\in K_j$, pick $z\in\tilde Z_j$ with $\|x-z\|_2\le r$.
The smallest eigenvalue of $\sym DT_j$ changes by at most $\|DT_j(x)-DT_j(z)\|_2\le L_Dr$ between $z$ and $x$, so $\sym DT_j(x)\succeq\mu_0I$ by~(i).
Integrating $DT_j$ along segments of the convex set $K_j$, as in \Sec\ref{sec:inj}, shows that $T_j$ is strongly monotone on $K_j$ with modulus $\mu_0$.
If $x\in C_j$, then $z$ is within distance $r$ of $C_j$ and $\|T_j(x)-T_j(z)\|_2\le br$, so $T(x)=T_j(x)\in Y_j$ by~(ii).
The images of the cells therefore lie in the disjoint sets $Y_j$.
\end{proof}

\subsection{Proofs for \Sec\ref{sec:oos}}\label{app:oos}

\begin{proof}[Proof of Theorem~\ref{thm:oos}]
(a) Let $x\in\I\cap C_j$, and pick $z\in Z_j$ with $\|x-z\|_2\le r$.
Then $T_\theta(x)=T_{\theta,j}(x)$ lies within $br$ of $T_{\theta,j}(z)$, so $g(T_\theta(x))\le g(T_{\theta,j}(z))+M_gbr\le0$.
With $g_j$ in place of $g$, the same argument gives $g_j(T_\theta(x))\le0$, and hence $g(T_\theta(x))\le0$.

(b) Let $\Delta_n=\sup_{\theta\in\Theta}\bigl(\Expect h(T_\theta(X))-\Expect_{P_n}h(T_\theta(X))\bigr)$, which is measurable since the difference is continuous in $\theta$.
If $\Delta_n\le\epsilon_n$, then every $\theta\in\Theta$ that satisfies condition~(ii) has $\Expect h(T_\theta(X))\le\Expect_{P_n}h(T_\theta(X))+\epsilon_n\le0$, and Assumption~\ref{ass:constraints} gives the bound on the probability.
With the functions $h_j$ in place of $h$ on the cells, the argument after~\eqref{eq:surrogate} gives this bound instead, and the rest of the proof does not change.
It therefore suffices to show that $\Delta_n\le\epsilon_n$ with probability at least $1-\gamma$.

We first bound the expectation of $\Delta_n$ through a finite net.
Let $\varepsilon=D_\Theta/\sqrt n$, and let $\Theta_\varepsilon\subseteq\Theta$ be an $\varepsilon$-net of $\Theta$ with at most $(3D_\Theta/\varepsilon)^{n_\theta}=(9n)^{n_\theta/2}$ points~\cite[Lemma~4.2.6 and Proposition~4.2.12]{vershynin2018high}.
Moving $\theta$ to its nearest point in the net changes $h(T_\theta(x))$ by at most $M_h\chi_0\varepsilon$ for every $x\in\X$, so it changes the difference $\Expect h-\Expect_{P_n}h$ by at most $2M_h\chi_0\varepsilon$.
At each point of the net, this difference is a mean of $n$ independent centered variables with range $2h_{\max}$, so by Hoeffding's lemma, its expected maximum over the net is at most $h_{\max}\sqrt{2\log|\Theta_\varepsilon|/n}$.
Hence
\[
\Expect\Delta_n\le\frac{2M_h\chi_0D_\Theta+h_{\max}\sqrt{n_\theta\log(9n)}}{\sqrt n}.
\]
Replacing one sample changes $\Delta_n$ by at most $2h_{\max}/n$, so by McDiarmid's inequality, $\Delta_n$ exceeds its expectation by at most $h_{\max}\sqrt{2\log(1/\gamma)/n}$ with probability at least $1-\gamma$, and the two bounds add up to $\epsilon_n$.
\end{proof}

\begin{proof}[Proof of Theorem~\ref{thm:nearopt}]
We compare $\hat\theta_n$ with a solution of~\eqref{eq:ctcvx} under $P$ with twice the chance margin, which is feasible for the problem that $\hat\theta_n$ solves.

We first bound the errors of the sample averages.
Let $\ell_\theta(x)=\|T_\theta(x)-x\|_2^2+\xi\bigl(V(T_\theta(x))-\log\det\sym DT_\theta(x)\bigr)$, so that $\mathcal J(\theta)=\Expect\ell_\theta(X)$ up to the constant $\xi\Expect\log p(X)$, which we drop, and let $\mathcal J_n(\theta)=\Expect_{P_n}\ell_\theta(X)$.
Under Assumption~\ref{ass:convex}, $\ell_\theta(x)$ has a finite range $R_\ell$ over $\theta\in\Theta$ and $x\in\X$, and it is Lipschitz in $\theta$ with a constant $L_\ell$ that does not depend on $x$.
The argument for Theorem~\ref{thm:oos}(b), applied to both $\mathcal J-\mathcal J_n$ and $\mathcal J_n-\mathcal J$ on the net, gives $|\mathcal J(\theta)-\mathcal J_n(\theta)|\le\eta_n$ for every $\theta\in\Theta$ with probability at least $1-\gamma$, where
\[
\eta_n=\frac{2L_\ell D_\Theta}{\sqrt n}+R_\ell\sqrt{\frac{n_\theta\log(9n)}{2n}}+R_\ell\sqrt{\frac{\log(1/\gamma)}{2n}}.
\]
The second term accounts for the maximum over the net, which now runs over $2|\Theta_\varepsilon|\le(9n)^{n_\theta}$ variables.
The same argument for $h$ and for $-h$ gives $|\Expect h(T_\theta(X))-\Expect_{P_n}h(T_\theta(X))|\le\epsilon_n$ for every $\theta\in\Theta$ with probability at least $1-2\gamma$.
With probability at least $1-3\gamma$, both bounds hold, and $T_{\hat\theta_n}$ satisfies the constraints of~\eqref{eq:exact} by Theorem~\ref{thm:oos}.

Now let $v(s)$ be the optimal value of~\eqref{eq:ctcvx} under $P$ with $\epsilon_h=s$, so that $v(0)=\mathcal J^\star$.
By assumption, $v(\bar s)<\infty$ for some $\bar s>0$, and $v$ is convex, as the optimal value of a convex program whose right-hand side is linear in $s$.
Let $n$ be large enough that $2\epsilon_n\le\bar s$, and let $\theta^\star$ attain $v(2\epsilon_n)$, which is possible since $\Theta$ is compact and the functions in~\eqref{eq:ctcvx} are continuous.
Then $\Expect_{P_n}h(T_{\theta^\star}(X))\le-2\epsilon_n+\epsilon_n=-\epsilon_n$, so $\theta^\star$ is feasible for the problem that $\hat\theta_n$ solves, which therefore has a solution, and
\[
\mathcal J(\hat\theta_n)\le \mathcal J_n(\hat\theta_n)+\eta_n\le \mathcal J_n(\theta^\star)+\eta_n\le \mathcal J(\theta^\star)+2\eta_n=v(2\epsilon_n)+2\eta_n.
\]
By convexity, $v(2\epsilon_n)\le \mathcal J^\star+2\epsilon_n(v(\bar s)-\mathcal J^\star)/\bar s$.
Both $\epsilon_n$ and $\eta_n$ are at most a constant times $\sqrt{(n_\theta\log n+\log(1/\gamma))/n}$ for $n\ge2$, which gives the bound.
\end{proof}

\subsection{Proofs for \Sec\ref{sec:cells}}\label{app:cells}

\begin{proof}[Proof of Lemma~\ref{lem:cellmargin}]
For $x\in\I$, pick $z\in Z$ with $\|x-z\|_2\le r$, and let $j$ be the allowed piece of the condition at $z$.
For every forbidden $i$, the mean value theorem gives $s_j(x)-s_i(x)\ge s_j(z)-s_i(z)-L_sr>0$.
Hence no forbidden piece attains the maximum at $x$, and $x$ lies in the cell of an allowed piece.
\end{proof}

\begin{proof}[Proof of Lemma~\ref{lem:band}]
We build the scores from distances to the samples.
Let $F_j$ be the set of samples with label $j$, let $F$ be the set of all samples with a forbidden label, and read the distance to an empty set as a large constant.
Every point of $F$ is free, so it lies farther than $\bar r$ from $\I$, while $Z$ lies within $r$ of $\I$, so the smallest distance $d_0$ between $F$ and $Z$ satisfies $d_0>\bar r-r\ge L_sr/\hat L_s$.
Fix $L'<\hat L_s$ with $L'd_0>L_sr$, and for $\varepsilon>0$, let
\begin{align*}
s_j(x)&=L'\dist(x,F)-\varepsilon-\varepsilon\dist(x,F_j)&&\text{for allowed }j,\\
s_i(x)&=-\varepsilon\dist(x,F_i)&&\text{for forbidden }i.
\end{align*}

For small $\varepsilon$, these scores satisfy the constraints of~\eqref{eq:classify} strictly with $t=0$.
At a sample with a forbidden label $\ell$, $s_\ell=0$, and every other score is negative, since the samples are distinct.
At a sample with an allowed label $\ell$, $s_\ell=L'\dist(x,F)-\varepsilon$ is positive, while the forbidden scores are at most zero and the other allowed scores are smaller by $\varepsilon\dist(x,F_j)>0$.
At $z\in Z$, $s_{j(z)}(z)-s_i(z)\ge L'd_0-\varepsilon-\varepsilon\dist(z,F_{j(z)})>L_sr$ for every forbidden $i$.

For small $\varepsilon$, the difference of an allowed and a forbidden score is Lipschitz with constant $L'+2\varepsilon<\hat L_s$, and that of any other two scores with constant $2\varepsilon<L_s$.
Convolving all the scores with a smooth probability density supported in a small ball makes them continuously differentiable and keeps these Lipschitz constants.
If the ball is small enough, it also keeps the finitely many strict inequalities, so the constraints hold for some $t>0$.
\end{proof}

\end{document}